%% file: arxiv.tex
\documentclass[10pt,twocolumn,letterpaper]{article}

\usepackage[pagenumbers]{cvpr} 

\usepackage{xspace}
\usepackage[table]{xcolor}
\usepackage{multirow}
\usepackage{array}
\usepackage{graphicx}
\usepackage{amsmath}
\usepackage{amssymb}
\usepackage{pifont}
\usepackage{makecell}
\usepackage{enumitem}

\input{preamble}

\definecolor{cvprblue}{rgb}{0.21,0.49,0.74}
\usepackage[pagebackref,breaklinks,colorlinks,allcolors=blue]{hyperref}
\usepackage[capitalize]{cleveref}

\crefname{section}{Sec.}{Secs.}
\Crefname{section}{Section}{Sections}
\crefname{table}{Tab.}{Tabs.}   
\Crefname{table}{Table}{Tables}
\crefname{figure}{Fig.}{Figs.}
\Crefname{figure}{Figure}{Figures}
\crefname{equation}{Eq.}{Eqs.}
\Crefname{equation}{Equation}{Equations}

\def\confName{CVPR}
\def\confYear{2027}

\title{CoTAG: Post-Training Visual Autoregressive Models in Native Code Space}

\author{
Chao Tang\textsuperscript{1,2,*}\quad
Ye Tian\textsuperscript{1,2}\quad
Qingyu Shi\textsuperscript{1}\quad
Yueyi Sun\textsuperscript{1}\quad
Tian Ye\textsuperscript{3}\quad
Jianzong Wu\textsuperscript{1}\\[2pt]
Wanggui He\textsuperscript{2}\quad
Mushui Liu\textsuperscript{2}\quad
Aixi Zhang\textsuperscript{2}\quad
Jason Li\textsuperscript{4}\quad
Hao Jiang\textsuperscript{2}\quad
Yunhai Tong\textsuperscript{1}\\[6pt]
{\normalsize \textsuperscript{1}Peking University\quad
\textsuperscript{2}Taobao \& Tmall Group of Alibaba}\\[2pt]
{\normalsize \textsuperscript{3}The Hong Kong University of Science and Technology (Guangzhou)\quad
\textsuperscript{4}Nanyang Technological University}\\[6pt]
{\normalsize Code: \url{https://github.com/Multimedia-Semantic-Analytics-Lab/CoTAG}}
}

\begin{document}

\twocolumn[{%
\maketitle
\vspace{-8mm}
\renewcommand\twocolumn[1][]{#1}%
\begin{center}
    \centering
\vspace{-4mm}
\includegraphics[width=1.0\textwidth]{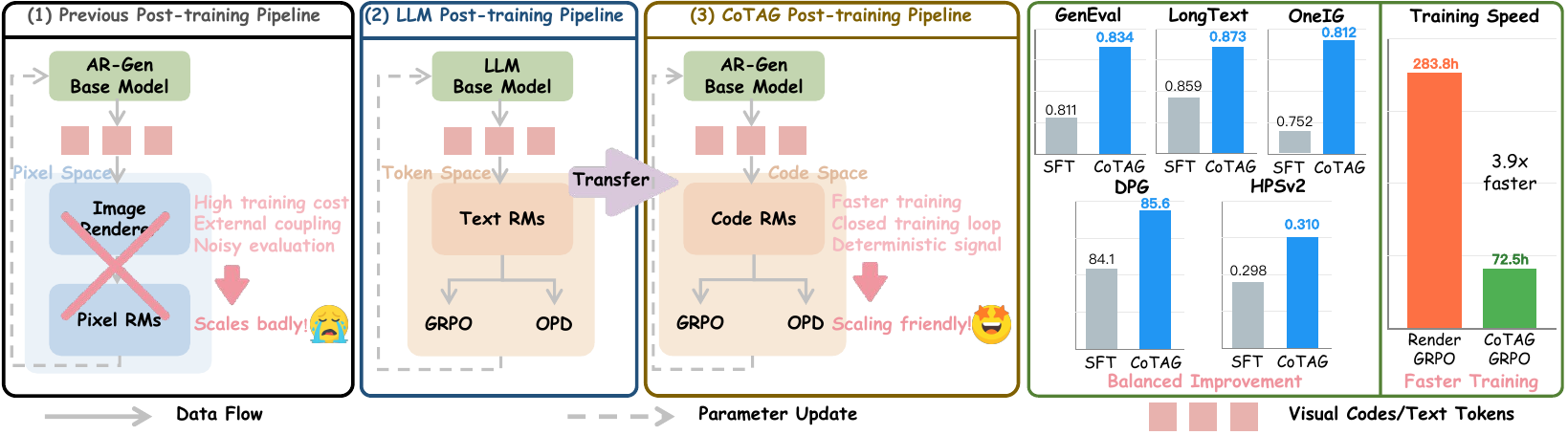}
\vspace{-8mm}
\captionof{figure}{
\textbf{Comparison of three post-training paradigms.}
\textbf{(1)}~Previous pipelines render every rollout into pixels for reward evaluation, incurring a costly decoder forward pass, relying on external serving infrastructure, and introducing stochastic decoding noise at each step.
\textbf{(2)}~LLM post-training operates directly on native text tokens with no intermediate representation.
\textbf{(3)}~\textbf{CoTAG} transfers this paradigm to visual codes: a one-time distillation converts pixel rewards into code-space reward models (Code RMs), after which both stages (GRPO and OPD) train entirely within the code space.
By closing the training loop without an external renderer, CoTAG achieves \textbf{a 3.9$\times$ speedup} during the RL training stage. 
And the full pipeline achieves balanced improvements across all five benchmarks over the SFT baseline.
}    
\label{fig:teaser}
\end{center}
\vspace{-2mm}
}]

{\renewcommand\thefootnote{\fnsymbol{footnote}}\footnotetext[1]{Work done as an intern at Taobao \& Tmall Group of Alibaba.}}

\input{sec/0_abstract}
\input{sec/1_intro}
\input{sec/2_related}
\input{sec/3_method}
\input{sec/4_experiments}
\input{sec/5_conclusion}
\input{sec/6_llm_usage}

{\small
\section*{Acknowledgements}
This work is supported by the National Key Research and Development Program of China (No. 2023YFC3807600).
}

{
    \small
    \bibliographystyle{ieeenat_fullname}
    \bibliography{main}
}

\input{sec/X_suppl}

\end{document}

%% file: preamble.tex
\usepackage{booktabs}
\usepackage{colortbl}
\usepackage{multirow}
\usepackage{amsmath,amssymb}
\usepackage{xspace}
\usepackage{float}
\usepackage{graphicx}
\usepackage{caption}

\floatstyle{ruled}
\newfloat{algorithm}{t}{loa}
\floatname{algorithm}{Algorithm}
\usepackage{algpseudocode}
\renewcommand{\algorithmicrequire}{\textbf{Input:}}



%% file: sec/0_abstract.tex
\begin{abstract}

Post-training an autoregressive (AR) image generator with reinforcement learning currently requires decoding every sampled rollout into pixels for evaluation by a pixel-space reward model. 
This rendering step dominates the training loop, requires dedicated serving infrastructure alongside the trainer, and evaluates a stochastic reconstruction rather than the policy's exact output. 
As post-training scales toward industrial deployment, this dependency becomes increasingly restrictive, underscoring the need for a render-free post-training paradigm. 
To overcome this bottleneck, we leverage the model's native generative interface. 
Since the policy outputs a discrete sequence of visual codes, structurally identical to text tokens, rewards can be defined directly in this space, closing the training loop without pixel decoding. 
We term the resulting framework \textbf{CoTAG} (\textbf{Co}de-space \textbf{T}raining for \textbf{A}utoregressive \textbf{G}eneration models). 
First, we introduce \textbf{Code-Space GRPO}, which replaces pixel-space evaluators with code-space reward models distilled once from rollout data. 
Our rank-fidelity analysis reveals three key properties that make code-space evaluation uniquely suited for group-relative optimization: rendering-noise elimination, feedback consistency, and a GRPO-complementary error structure. 
Building on the efficiency of code-space training, we further propose \textbf{Code-Space MOPD}, a multi-teacher on-policy distillation pipeline that fuses reward-specific specialists into a single student via per-token online policy distillation. 
%
%
Experiments on five benchmarks show that Code-Space GRPO matches or surpasses its pixel-space equivalent while fully removing the rendering bottleneck.
Meanwhile, Code-Space MOPD delivers balanced gains across all dimensions by distilling three different reward signals directly in the code space.
%
\iftoggle{cvprfinal}{Code is available at \url{https://github.com/Multimedia-Semantic-Analytics-Lab/CoTAG}.}{Code will be released.}
\end{abstract}

%% file: sec/1_intro.tex
\vspace{-4mm}
\section{Introduction}
\label{sec:intro}

Post-training an AR image generator currently entails rendering every rollout it explores.
Existing reinforcement learning (RL) methods for image generation~\cite{argrpo,t2ir1,dancegrpo} decode each sampled sequence of visual codes into pixels and evaluate the resulting image using a pixel-space reward model~\cite{hpsv2,imagereward,hpsv3,spectrareward,pickscore,clipscore}.
This rendering dependency is a structural bottleneck, not merely a computational cost.
The renderer's forward pass dominates the computation in the training loop and is the only stage that must exit the native training process.
Consequently, reward evaluation is deployed as an external service alongside the trainer, forcing deployments to partition GPUs between training and serving (consuming up to one in eight GPUs in recent systems~\cite{alphagrpo}) and tethering the entire pipeline to a complex serving topology.
Meanwhile, industrial-scale post-training of large language models (LLMs) has already shed this tight coupling by separating generation and training onto independent resource pools~\cite{areal,verlasync}. However, visual post-training cannot adopt this paradigm as long as its reward signal remains gated behind a pixel-space renderer.
Furthermore, the reward is computed on a downstream reconstruction rather than on the policy's exact output. Because stochastic decoding can assign different rewards to the exact same visual codes, the policy may learn to exploit renderer artifacts rather than genuinely improving image quality.
These limitations show that pixel-space rewards, inherently tied to decoding, are the primary bottleneck in the training pipeline, highlighting the need for a render-free post-training paradigm tailored to visual generation, specifically for AR image generators in our work.

Overcoming this obstacle is made possible by the generative interface itself, echoing solutions long established for LLMs. Post-training paradigms such as reinforcement learning from human feedback (RLHF)~\cite{rlhf}, group relative policy optimization (GRPO)~\cite{deepseekmath,deepseekr1}, and on-policy distillation (OPD)~\cite{opd,mopd,opsd} operate directly on the token sequences produced by the policy, bypassing intermediate representations and per-step decoding. Aligning a visual AR model naturally follows the same principle. 
It emits discrete visual codes token-by-token~\cite{llamagen,var,uniar}, mirroring text generation in LLMs, while the renderer acts merely as a frozen downstream module that decodes completed sequences into pixels.
Because the policy natively outputs discrete token sequences, rewards can be defined directly within this space, allowing standard LLM post-training objectives to be applied without modification.
We formalize this insight into \textbf{CoTAG} (\textbf{Co}de-space \textbf{T}raining for \textbf{A}utoregressive \textbf{G}eneration models), a two-stage post-training framework.
Its first stage aligns the policy with a target reward, while its second stage fuses multiple reward-specific specialists into a single unified student.

We instantiate the first stage as \textbf{Code-Space Group Relative Policy Optimization (Code-Space GRPO)}.
A code-space reward model (Code RM), distilled once from pixel-space reward signals on offline rollout data, directly scores (prompt, code) pairs, enabling the direct application of standard GRPO.
The primary advantage of evaluating rewards in the code space lies not in absolute per-step accuracy, but in its favorable error structure.
Specifically, nearly all of the reward model's approximation error manifests as prompt-level bias, which group normalization eliminates exactly, while the stochastic noise introduced by repeated rendering vanishes with the renderer.
We formalize the admissibility of such a reward model through a rank-fidelity analysis, proving that a code RM only needs to preserve the relative ordering of rollouts within each group, the exact signal leveraged by group normalization.

Closing the training loop in the code space fundamentally repositions the role of rendering.
The decoder no longer resides on the critical training path; instead, it transitions into an asynchronous, offline instrument used to re-score stored rollouts, refresh the reward model, and audit the policy against pixel-space ground truth.
Reward scoring thus becomes a lightweight, local computation within the training process, aligning seamlessly with the co-located, pluggable scoring stages of modern decoupled post-training systems~\cite{areal,verlasync,asyncrlhf}. The active training loop no longer queries any external service, fulfilling the core prerequisite of disaggregated training regimes.

Eliminating the renderer from the loop also transforms the economics of multi-objective training.
Reward-specific specialists become inexpensive enough to train at scale, making the LLM multi-teacher distillation paradigm~\cite{mopd} practically viable for visual AR models.
Specifically, we train dedicated specialists for distinct quality dimensions using Code-Space GRPO, and subsequently fuse them into a single student via per-token, on-policy distillation.
Leveraging dense per-token supervision, this \textbf{Code-Space Multi-teacher On-policy Distillation (Code-Space MOPD)} stage enables the student to achieve well-rounded quality in only a small fraction of the optimization steps required by reward-based RL.

Experiments on a large unified visual AR model~\cite{uniar} across five benchmarks substantiate both claims.
Code-Space GRPO matches or surpasses pixel-space GRPO while operating entirely free of rendering dependencies during training.
Meanwhile, Code-Space MOPD simultaneously improves upon the supervised baseline across all evaluated dimensions, effectively synthesizing the strengths of the individual specialists it distills.

Our main contributions are summarized as follows:
\begin{itemize}
    \item We introduce \textbf{Code-Space GRPO} for visual AR models, replacing pixel-space evaluation with distilled code-space reward models and supporting a theoretical rank-fidelity analysis that establishes an admission criterion for these models. 
    This eliminates the rendering bottleneck and its associated serving infrastructure from the training loop.

    \item We propose \textbf{Code-Space MOPD}, successfully adapting multi-teacher on-policy distillation to AR image generation and demonstrating that advanced LLM post-training pipelines can seamlessly transfer to the visual domain.

    \item We extensively validate our framework across five benchmarks and multiple reward signals, demonstrating the efficiency of the full specialist-training and distillation pipeline on a unified backbone.
\end{itemize}

%% file: sec/2_related.tex
\section{Related Work}
\label{sec:related}

\begin{figure*}[t]
\centering
\includegraphics[width=\textwidth]{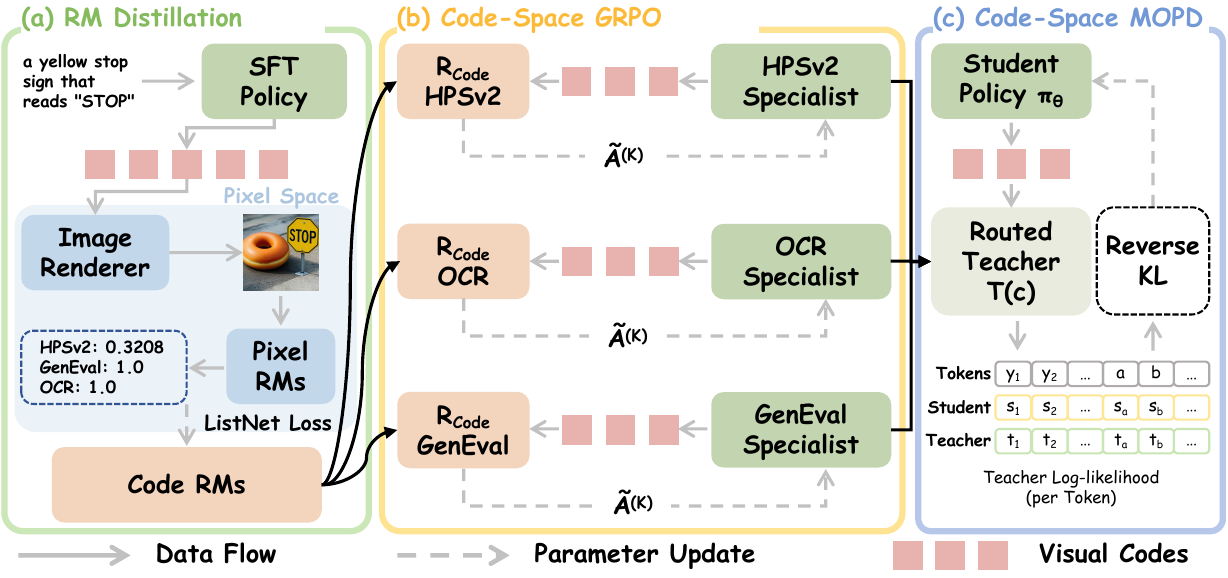}
\vspace{-8mm}
\caption{\textbf{The CoTAG pipeline.} (a)~A one-time distillation converts pixel-space reward signals into code-space reward models (Code RMs). The blue region marks the pixel space where decoded images are scored. (b)~Stage 1 trains reward-specific specialists with Code-Space GRPO entirely on discrete visual codes. (c)~Stage 2 fuses these specialists into a single student via multi-teacher, per-token on-policy distillation (Code-Space MOPD). Solid arrows denote data flow, while dashed arrows indicate parameter updates.}
\label{fig:method}
\vspace{-5mm}
\end{figure*}

\noindent\textbf{Autoregressive Visual Generation Models.}
We focus on AR generators that emit discrete visual codes from a finite vocabulary and provide token likelihoods before a pretrained renderer decodes sequences into pixels~\cite{llamagen,var,uniar}. Established by VQ tokenization~\cite{vqgan,dalle1,dalle2,parti} and refined via masked generation and advanced tokenizers~\cite{muse,magvit}, AR models now rival diffusion across scales through LLM-style backbones, next-scale prediction, and bitwise tokenizers~\cite{llamagen,var,mar,infinity,mvar,fluid}. Unified multimodal transformers integrate visual understanding and generation~\cite{chameleon,emu3,janus,harmon,nexusgen,unifluid,emu35}. Our backbone, UniAR~\cite{uniar}, scales AR generation to 9B parameters using BSQ~\cite{bsq} codes.

\noindent\textbf{RL for Image Generation.}
Aligning visual generators relies on reward models~\cite{imagereward,spectrareward,pickscore,hpsv2,ict,hpsv3}. Early diffusion RL cast denoising as an MDP~\cite{ddpo,dpok}, backpropagated through sampling~\cite{draft}, or optimized preferences~\cite{diffusiondpo}. Recent works adopt GRPO~\cite{deepseekmath,deepseekr1} across DiTs, flow matching, masked models, and video~\cite{dancegrpo,flowgrpo,diffusionnft,maskgrpo,branchgrpo,treegrpo,udmgrpo,cogrpo,gcpo}. While recent studies learn rewards on diffusion/flow latents to skip the VAE~\cite{lasro,dollar,lpo}, they still execute the heavy denoising network during training. For AR generators, GRPO currently relies on pixel-space rewards~\cite{argrpo,t2ir1,reasongenr1,alphagrpo,eggrpo,shortcoti,unigrpo}, incurring costly decoder passes and external serving overhead. We shift evaluation entirely into the discrete code space, bypassing the full rendering pipeline (including the DiT decoder) while maintaining native compatibility with token-level LLM objectives.

\noindent\textbf{On-Policy Distillation.}
To overcome the distribution mismatch of offline knowledge distillation~\cite{kd,seqkd,policydistillation}, OPD trains students on self-generated rollouts under online teacher guidance~\cite{opd,minillm,distillm}, outperforming verifiable-reward RL in quality and sample efficiency~\cite{opsd,sdrlvr,rosd,opdsurvey}. In visual generation, this concept drives distribution matching for one-step diffusion and flow matching~\cite{dmd,dmd2,tdm,flowopd,selfopd,faopd,diffusionopsd}. In AR visual generation, however, OPD has been limited to model compression~\cite{varkd} and few-step video~\cite{opsdv}. While VARKD~\cite{varkd} notes that long sequences and ambiguous tokens hinder transfer, our compact sequences ($T{=}256$), shared SFT initialization, and one-hot routing ensure faithful distillation. Finally, multi-teacher OPD (MOPD) fuses specialized teachers via token-level guidance~\cite{mopd,camopd}. Our Code-Space MOPD seamlessly adapts this paradigm to visual AR models. To the best of our knowledge, we are the first to achieve this.

%% file: sec/3_method.tex
\section{Method}
\label{sec:method}

LLM post-training objectives like GRPO, OPD, and MOPD rely solely on per-token likelihoods over a discrete vocabulary and sequence-level rewards (Sec.~\ref{sec:prelim}). Since visual AR policies output discrete code sequences, these paradigms apply directly once rewards are defined in code space. 
As shown in Fig.~\ref{fig:method}, CoTAG applies two decoder-free stages to a visual AR policy $\pi_\theta$. \textbf{Code-Space GRPO} (Sec.~\ref{sec:rfgrpo}) aligns the policy with a specific reward evaluated on visual codes, bypassing the pixel decoder. \textbf{Code-Space MOPD} (Sec.~\ref{sec:mopd}) then fuses multiple reward-specific specialists from Stage 1 into a single student via multi-teacher, per-token online distillation.

\subsection{Preliminaries}
\label{sec:prelim}

\noindent
\textbf{Autoregressive Image Generation.}
In UniAR, given a text condition $c$, the trainable autoregressive policy $\pi_\theta$ generates a discrete visual code sequence $\mathbf{x}$ via:
\begin{equation}
    \pi_\theta(\mathbf{x} \mid c) = \prod_{t=1}^{T} \pi_\theta(x_t \mid x_{<t}, c).
    \label{eq:ar_factor}
\end{equation}
A frozen renderer $\mathcal{D}$ then stochastically decodes $\mathbf{x}$ into a pixel image $I = \mathcal{D}(\mathbf{x}; \omega)$ with random seed $\omega$. Thus, $\mathbf{x}$ is the direct output of the policy $\pi_\theta$, while $I$ serves as its stochastic downstream rendering.

\noindent
\textbf{GRPO.}
For each prompt $c$, GRPO samples $K$ rollouts $\{\mathbf{x}^{(k)}\}_{k=1}^K$ with rewards $\{r^{(k)}\}_{k=1}^K$, computing group-normalized advantages via group mean $\bar{r}$ and standard deviation $\sigma_r$:
\begin{equation}
    \hat{A}^{(k)} = \frac{r^{(k)} - \bar{r}}{\sigma_r + \epsilon}.
    \label{eq:grpo_advantage}
\end{equation}
The policy $\pi_\theta$ is then updated via the clipped surrogate objective:
\begin{equation}
\begin{aligned}
    \mathcal{L}_\mathrm{GRPO} = -\,\mathbb{E}\!\bigg[\frac{1}{KT}\sum_{k=1}^{K}\sum_{t=1}^{T}
    &\min\!\Big(\rho_t^{(k)} \hat{A}^{(k)},\;
    \hat{\rho}_t^{(k),\mathrm{cl}}\, \hat{A}^{(k)}\Big)\bigg]\\
    &\quad + \beta\, D_\mathrm{KL}\big(\pi_\theta \,\|\, \pi_\mathrm{ref}\big),
\end{aligned}
\label{eq:grpo_loss}
\end{equation}
where $\rho_t^{(k)} = \pi_\theta(x_t^{(k)} \mid x_{<t}^{(k)}, c)\,/\,\pi_{\theta_\mathrm{old}}(x_t^{(k)} \mid x_{<t}^{(k)}, c)$ is the per-token importance ratio, $\hat{\rho}_t^{(k),\mathrm{cl}} = \mathrm{clip}(\rho_t^{(k)}, 1-\epsilon_c, 1+\epsilon_c)$ is its clipped version, and $\pi_\mathrm{ref}$ is a frozen reference policy. Two structural facts matter here. First, the advantage depends only on within-group normalized rewards, so any within-group positive affine transformation leaves the update unchanged up to the normalization stabilizer (exactly unchanged if zero). Minimally, the update consumes the within-group rollout order. Second, the objective relies entirely on per-token likelihoods over a discrete vocabulary, without any pixels, decoders, or continuous representations.

\noindent
\textbf{OPD and MOPD.}
On-policy distillation trains a student $\pi_\theta$ on its own sequences under teacher guidance. The student samples completions on policy; following standard per-token on-policy distillation practice, we optimize a per-token surrogate of the reverse KL to a domain teacher $\pi_{\phi_d}$, one teacher per domain $d$: the prefixes are sampled from the student but treated as fixed inputs, so the sampling distribution is stopped, and the sequence-level log-ratio is truncated to the current-token gap, yielding a per-token coefficient on the student's score function,
\begin{equation}
\begin{aligned}
    \nabla_\theta \mathcal{L}_{\mathrm{revKL}}
    = -\,\mathbb{E}\!\bigg[\frac{1}{|\mathbf{y}|}\sum_{t}
    \big(&\log \pi_{\phi_d}(y_t) - \log \pi_\theta(y_t)\big)\\
    &\cdot\, \nabla_\theta \log \pi_\theta(y_t)\,\bigg],
\end{aligned}
\label{eq:mopd_grad}
\end{equation}
where all token-level probabilities are conditioned on the prefix and the prompt, and the coefficient is a dense, per-token advantage
\begin{equation}
    \hat{A}_t = \mathrm{sg}\!\left[\log \pi_{\phi_d}(y_t) - \log \pi_\theta(y_t)\right]
    \label{eq:opd_advantage}
\end{equation}
under a stop-gradient. The resulting update is the exact gradient of a token-level weighted cross-entropy surrogate rather than of the sequence-level reverse KL itself, whose exact gradient would couple each token to downstream log-ratio terms; the two coincide under the fixed-prefix approximation. Multi-teacher On-policy Distillation (MOPD) routes each prompt to a domain teacher and uses this signal to distill several specialists into a single student. Like GRPO, the objective is expressed entirely through per-token likelihoods over a finite vocabulary.

\subsection{Code-Space GRPO}
\label{sec:rfgrpo}

While post-training an AR image generation model, we usually freeze the renderer, and the visual codes become the policy's direct output. A reward model defined on the pair $(c, \mathbf{x})$, a lossless characterization of its output with no intervening transformation, therefore evaluates the policy itself. A pixel-space reward $R_\mathrm{pixel}(c, \mathcal{D}(\mathbf{x}; \omega))$, by contrast, evaluates a stochastic downstream rendering of that output, under which the same codes receive different rewards across decodings. The natural target for evaluation in the code space is the renderer-expected reward
\begin{equation}
    \bar{R}(c, \mathbf{x}) = \mathbb{E}_{\omega}\!\left[
        R_\mathrm{pixel}\big(c,\, \mathcal{D}(\mathbf{x}; \omega)\big)\right],
    \label{eq:expected_reward}
\end{equation}
the mean pixel score of a candidate over the renderer's randomness. A frozen code-space reward model (RM) is deterministic. Once fitted, it returns the same score for the same codes and can in principle represent this expectation, whereas a single pixel evaluation is one draw from it. Code-space placement is thus more direct and more natural, but it trades evaluation noise for proxy error, a systematic component that a drifting policy could in principle exploit. We quantify this trade in the calibration study below rather than claim immunity to it.

\noindent\textbf{Rank-Fidelity Analysis.}
Let a group consist of a prompt with $K$ candidate code sequences and reference scores $\mathbf{y}_g$, and compare two scoring rules on the same candidates under the same reference: the code-space scores $\widehat{r}_{gi} = f_\varphi(c, \mathbf{x}_{gi})$ from a code-space reward model $f_\varphi$ with parameters $\varphi$, and the pixel scores $r^{\mathrm{pix},\omega}_{gi} = R_\mathrm{pixel}(c, \mathcal{D}(\mathbf{x}_{gi}; \omega))$. With $\mathbf{z}_g$ and $\widehat{\mathbf{z}}_g$ the centered, unit-normalized rank vectors of $\mathbf{y}_g$ and $\widehat{\mathbf{r}}_g$, the within-group Spearman correlation is $\rho_g = \widehat{\mathbf{z}}_g^{\mathsf T}\mathbf{z}_g$, with prompt average $\rho_{\mathrm{pg}}$. Expanding the squared distance between the normalized rank vectors yields the exact identity
\begin{equation}
    \ell_g = \lVert \widehat{\mathbf{z}}_g - \mathbf{z}_g\rVert_2^2 = 2(1 - \rho_g),
    \label{eq:rank_error}
\end{equation}
and averaging over the group set $\mathcal{G}$ gives
\begin{equation}
    L_{\mathrm{rank}} = \frac{1}{|\mathcal{G}|}\sum_{g} \ell_g = 2(1 - \rho_{\mathrm{pg}}),
    \label{eq:rank_identity}
\end{equation}
with no distributional assumptions. Additive shifts, positive rescaling, and strictly monotone transformations of the scores leave the ranks, and hence $\rho_g$, unchanged, which is why $\rho_{\mathrm{pg}}$ is the right fidelity measure for a group-relative trainer. Write the RM's error on a candidate as $\widehat{r}_{gi} = y_{gi} + b_c + e_{gi}$, where $b_c$ is a prompt-level bias shared by every rollout of the group and $e_{gi}$ is a code-specific residual; the split is exact by taking $b_c$ as the group mean of the error. The pixel deficit is structural. 
Decoder randomness is independent across candidates within a group, so its contribution to Eq.~\ref{eq:rank_identity} cannot be removed by any group-level operation, whereas a frozen RM is deterministic and concentrates its error in $b_c$, which cancels exactly when Eq.~\ref{eq:grpo_advantage} subtracts the group means, leaving only $e_{gi}$.

The analysis above is carried out on normalized rank vectors, but the trainer normalizes scores. To bridge the two, let $P = I_K - \mathbf{1}\mathbf{1}^{\mathsf T}\!/\,K$, with $I_K$ the $K{\times}K$ identity and $\mathbf{1}$ the all-ones vector, center a group of scores and note that the trainer computes
\begin{equation}
    \mathbf{a}(\mathbf{r}) = \frac{P\mathbf{r}}{s(\mathbf{r}) + \varepsilon_0}, \qquad
    s(\mathbf{r}) = \Big(\frac{\lVert P\mathbf{r}\rVert_2^2}{K-1}\Big)^{1/2},
    \label{eq:score_norm}
\end{equation}
with $\varepsilon_0 = 10^{-4}$. Ignoring the stabilizer, the advantage vector has the same length $\sqrt{K-1}$ as the rank vector, but its direction is determined by score gaps rather than by ranks. Define the score direction $\mathbf{v}(\mathbf{r}) = P\mathbf{r}/\lVert P\mathbf{r}\rVert_2$ and the direction gap $d(\mathbf{r}) = \lVert\mathbf{v}(\mathbf{r}) - \mathbf{z}(\mathbf{r})\rVert_2$, where $\mathbf{z}(\mathbf{r})$ is the centered, unit-normalized rank vector of $\mathbf{r}$. The gap vanishes exactly when the centered scores are a positive affine image of the centered ranks. By the triangle inequality,
\begin{equation}
    \frac{\lVert \mathbf{a}(\widehat{\mathbf{r}}) - \mathbf{a}(\mathbf{y})\rVert_2}{\sqrt{K-1}}
    \le d(\widehat{\mathbf{r}}) + \sqrt{2(1-\rho_g)} + d(\mathbf{y}),
    \label{eq:triangle}
\end{equation}
where $\widehat{\mathbf{r}}$ is the predicted score vector and $\mathbf{y}$ the reference. The middle term is the rank error controlled exactly by $\rho_g$. The two direction gaps are the additional price of score-space normalization. With the stabilizer, writing $t(\mathbf{r}) = s(\mathbf{r})/(s(\mathbf{r}) + \varepsilon_0)$ adds a scale factor $|\widehat{t} - t_y|$ to the bound, which matters only for groups with near-zero score variance. For the local, unclipped update $\mathbf{g} = K^{-1}\sum_i a_i \mathbf{h}_i$, where $\mathbf{h}_i$ is the per-sample score-function gradient, the Cauchy-Schwarz inequality gives
\begin{equation}
    \lVert \widehat{\mathbf{g}} - \mathbf{g}_y\rVert_2^2
    \le \Big(\frac{1}{K}\sum_i \lVert \mathbf{h}_i\rVert_2^2\Big)\,
    \frac{\lVert \widehat{\mathbf{a}} - \mathbf{a}_y\rVert_2^2}{K}.
    \label{eq:grad_bound}
\end{equation}
This chain connects ranking fidelity to advantage error and to a local gradient-error bound. It is not a claim about benchmark improvement or convergence, since clipping, the KL anchor, and distribution shift all act on the actual optimization. The per-token distillation of Stage 2 bypasses group normalization altogether, so this threshold does not apply to it as a training guarantee. Together, these results constitute the admission criterion for a code-space RM:
\begin{equation}
    \rho_{\mathrm{pg}}^{\mathrm{code}} > \widehat{\rho}_{\mathrm{pg}}^{\mathrm{pixel}}.
    \label{eq:admission}
\end{equation}
The hat denotes an empirical estimate on calibration data.

\begin{table}[t]
\centering
\caption{\textbf{Calibration study.} Diff denotes paired differences, bounded from zero via prompt-level paired bootstrap ($2{,}000$ resamples). The Pixel column averages 20 decodes per candidate to estimate expected reward. Full metrics are in Appendix~\ref{subsec:suppl_calibration}. \textbf{Bold}: better per row.}
\vspace{-3mm}
\label{tab:calibration}
\resizebox{\linewidth}{!}{
\begin{tabular}{lccc}
\toprule
\textbf{Metric} & \textbf{Pixel} & \textbf{Code RM} & \textbf{Diff} \\
\midrule
Spearman $\rho_{\mathrm{pg}}$ & 0.7484 & \textbf{0.8876} & $+0.1392$ \\
Advantage sign agreement & 0.8364 & \textbf{0.9215} & $+0.0851$ \\
Relative advantage error$\downarrow$ & 0.4833 & \textbf{0.2476} & $-0.2357$ \\
Advantage cosine & 0.8124 & \textbf{0.9422} & $+0.1298$ \\
Re-decode ordering flips$\downarrow$ & 68.8\% & \textbf{0} & --- \\
Prompt-level bias share & --- & 98.0\% & --- \\
Direction gap $d(\hat{\mathbf{r}})$ & 0.2922 & 0.2934 & $+0.0012$ \\
\bottomrule
\end{tabular}}
\vspace{-7mm}
\end{table}

\noindent\textbf{Calibration Study.}
We validate the analysis on a held-out calibration set of $2{,}000$ prompts with $K{=}4$ candidate codes each, evaluating both scoring rules on the same candidates under the same pixel reference, with 20 repeated decodings per candidate exposing the renderer randomness. Table~\ref{tab:calibration} reports the headline comparison; full metrics appear in Appendix~\ref{subsec:suppl_calibration}. The admission criterion of Eq.~\ref{eq:admission} holds with a clear margin, confirmed by prompt-level paired bootstrap. The error structure matches the predictions. Repeated decoding flips the reward ordering of candidate pairs in most groups, introducing irreducible noise that no group-level operation can remove, while the Code RM never flips and concentrates nearly all of its prediction error in the prompt-level bias that group normalization cancels exactly. On the score-space side, the two rules' direction gaps are statistically indistinguishable and equal to the reference's own, so the advantage-error difference is consistent with being carried by the rank term of Eq.~\ref{eq:triangle}; Table~\ref{tab:calibration} confirms this directly, with the Code RM's normalized advantage error half that of single-decode pixel scoring and a higher advantage cosine. More details are provided in Appendix~\ref{subsec:suppl_calibration}.

\noindent\textbf{Code-Space Reward Models.}
We obtain such a reward model by distilling pixel-space rewards into the code space once, on SFT-policy rollout data, with the ListNet~\cite{listnet} ranking loss
\begin{equation}
    \mathcal{L}_\mathrm{ListNet} = -\sum_{g} \sum_{k \in g} p_k^{*} \log p_k,
    \label{eq:listnet}
\end{equation}
where
\begin{equation}
    p_k = \frac{\exp(f_k / \tau)}{\sum_{j \in g} \exp(f_j / \tau)}
    \label{eq:listnet_softmax}
\end{equation}
is the temperature-$\tau$ softmax of the Code RM scores $f_k = f_\varphi(c, \mathbf{x}_k)$, and $p_k^{*}$ is the corresponding softmax of the pixel-teacher scores. The objective is one-time, since a single pass of pixel scoring produces an RM that every subsequent run reuses, and it learns listwise preferences within each prompt group, matching the structure the analysis above prescribes. The reward model itself is a from-scratch Transformer over the concatenation of text tokens and BSQ visual codes, with a scalar reward head.

\noindent\textbf{Render-Free GRPO.}
With the RM in hand, Render-Free GRPO is literally GRPO with $r^{(k)} = R_\mathrm{code}(\mathbf{x}^{(k)}, c)$ substituted into Eq.~\ref{eq:grpo_advantage}, requiring no visual-domain adaptation. Algorithm~\ref{alg:rfgrpo} summarizes the loop, and the decoder is absent. Render-Free GRPO serves two roles. As a standalone aligner, it optimizes a single reward end-to-end and is the direct counterpart of pixel-space GRPO. As the specialist trainer for Stage 2, it produces one domain specialist per reward signal, which the next section consumes as teachers. In both roles, the reward is a single scalar per trajectory, and Stage 2 upgrades it to a dense, per-token signal. Every step of this pipeline stays in code space, so the decoder forward pass that dominates pixel-space RL disappears from the training loop, making Render-Free GRPO faster than the pixel-space counterpart under identical hyperparameters.

\begin{algorithm}[t]
\caption{Code-Space Render-Free GRPO}
\label{alg:rfgrpo}
{\small
\begin{algorithmic}[1]
\Require $\pi_\theta$, prompt set $\{c\}$, code-space RM $R_\mathrm{code}$, group size $K$
\For{each training step}
\State sample prompt $c$
\State draw $K$ rollouts $\mathbf{x}^{(k)} \sim \pi_\theta(\,\cdot \mid c)$ \Comment{no rendering}
\State score $r^{(k)} \leftarrow R_\mathrm{code}(\mathbf{x}^{(k)}, c)$ \Comment{on codes}
\State compute group-normalized advantage $\hat{A}^{(k)}$ \Comment{Eq.~\ref{eq:grpo_advantage}}
\State update $\theta$ with the clipped surrogate objective
\EndFor
\end{algorithmic}}
\end{algorithm}

\begin{algorithm}[t]
\caption{Code-Space MOPD (per-token, one-hot routing)}
\label{alg:mopd}
{\small
\begin{algorithmic}[1]
\Require $\pi_\theta$, specialists $\{\pi^{(d)}\}$, tagged prompts $\{(c, d)\}$, clip $\Delta$
\For{each training step}
\State sample tagged prompt $(c, d)$;\; load teacher $\pi^{(d)}$ \Comment{one-hot}
\State draw rollout $\mathbf{x} \sim \pi_\theta(\,\cdot \mid c)$ \Comment{no rendering}
\State compute $\log \pi^{(d)}(x_t \mid x_{<t}, c)$ \Comment{teacher forward}
\State $\hat{A}_t \leftarrow \mathrm{clip}\big(\mathrm{sg}[\log \pi^{(d)}(x_t) - \log \pi_\theta(x_t)],\, -\Delta,\, \Delta\big)$ \Comment{detached}
\State update $\theta$ with $\mathcal{L}_\mathrm{MOPD}$ \Comment{Eq.~\ref{eq:mopd_loss}}
\EndFor
\end{algorithmic}}
\end{algorithm}

\begin{table*}[t]
\centering
\caption{\textbf{Render-Free GRPO vs pixel-space GRPO.} All code-space methods use the same GRPO hyperparameters as the pixel baseline. \textbf{Bold}: Render-Free outperforms its paired pixel-space run; \textcolor{red}{red percentages}: improvement over SFT baseline for Render-Free GRPO rows. }
\vspace{-3mm}
\label{tab:main_results}
\resizebox{\linewidth}{!}{
\begin{tabular}{lllccccc}
\toprule
\textbf{Model} & \textbf{Reward} & \textbf{Data} & \textbf{HPSv2$\uparrow$~\cite{hpsv2}} & \textbf{GenEval$\uparrow$~\cite{geneval}} & \textbf{LongText$\uparrow$~\cite{longtext}} & \textbf{DPG$\uparrow$~\cite{dpgbench}} & \textbf{OneIG$\uparrow$~\cite{oneig}} \\
\midrule
SFT baseline & --- & --- & 0.298 & 0.811 & 0.859 & 84.12 & 0.752 \\
\midrule
Render GRPO & HPSv2 Pixel RM & BLIP3o & 0.308 & 0.820 & 0.872 & 84.18 & 0.733 \\
\rowcolor{black!8} Render-Free GRPO & HPSv2 Code RM & BLIP3o & \textbf{0.311}~{\color{red}\scriptsize(+4.4\%)} & \textbf{0.841}~{\color{red}\scriptsize(+3.7\%)} & 0.857 & \textbf{85.49}~{\color{red}\scriptsize(+1.6\%)} & \textbf{0.752} \\
\midrule
\multicolumn{8}{l}{\textit{\color{black!45}Transfer to ShareGPT-4o prompts with HPS reward}} \\
Render GRPO & HPSv2 Pixel RM & ShareGPT-4o & 0.309 & 0.816 & 0.848 & 84.67 & 0.744 \\
\rowcolor{black!8} Render-Free GRPO & HPSv2 Code RM & ShareGPT-4o & \textbf{0.310}~{\color{red}\scriptsize(+4.0\%)} & \textbf{0.827}~{\color{red}\scriptsize(+2.0\%)} & \textbf{0.860}~{\color{red}\scriptsize(+0.1\%)} & \textbf{85.36}~{\color{red}\scriptsize(+1.5\%)} & 0.701 \\
\midrule
\multicolumn{8}{l}{\textit{\color{black!45}Transfer to ShareGPT-4o prompts with GenEval reward}} \\
\rowcolor{black!8} Render-Free GRPO & GenEval Code RM & ShareGPT-4o & \textbf{0.301}~{\color{red}\scriptsize(+1.0\%)} & \textbf{0.841}~{\color{red}\scriptsize(+3.7\%)} & 0.833 & \textbf{85.47}~{\color{red}\scriptsize(+1.6\%)} & 0.711 \\
\bottomrule
\end{tabular}
}
\vspace{-6mm}
\end{table*}

\subsection{Code-Space MOPD}
\label{sec:mopd}

A single Code-Space GRPO run optimizes one reward axis, and capability dimensions do not co-optimize. Each single-reward specialist attains the strongest gain on its own dimension but shows uneven results elsewhere, so improving across various dimensions simultaneously requires fusing multiple objectives into one policy. The LLM community's answer is MOPD~\cite{mopd}, which trains domain specialists and distills them into a single student with per-token, on-policy guidance, attaining concurrent gains across evaluation dimensions. Two factors make the paradigm fit our setting. Economically, Render-Free GRPO cuts per-specialist cost, making the $N$-specialist-plus-fusion pipeline affordable on a single node. Structurally, MOPD's teacher signal is the per-token log-likelihood of a teacher policy evaluated on the student's own tokens, an object defined for any autoregressive policy over a finite vocabulary. Visual code specialists are exactly such policies, over the same vocabulary as the student. Hence, the distillation signal is natively computable in code space, and this process is also render-free.

Code-Space MOPD instantiates Eq.~\ref{eq:mopd_grad} by directly substituting text tokens with visual codes, as student and teachers are autoregressive policies over the same visual vocabulary. The specialist bank contains $N{=}3$ Stage-1 specialists, one per quality dimension: aesthetics (HPSv2), text rendering (OCR), and compositional accuracy (GenEval), each trained with its own Code RM. Each prompt carries a domain tag and is routed one-hot to exactly one teacher $T(c)$, preserving each specialist's domain of expertise at full strength. The student, initialized from the SFT policy, generates its own rollouts. Each rollout is scored at every token by the routed teacher. The per-token advantage is the clipped teacher--student log-likelihood gap,
\begin{equation}
    \hat{A}_t = \mathrm{clip}\!\left( \mathrm{sg}\!\left[\log \pi_{T(c)}(x_t) - \log \pi_\theta(x_t)\right],\; -\Delta,\; \Delta \right),
    \label{eq:mopd_advantage}
\end{equation}
and the Code-Space MOPD objective is the policy gradient under this signal,
\begin{equation}
    \mathcal{L}_\mathrm{MOPD} = -\,\mathbb{E}_{c,\, \mathbf{x} \sim \pi_\theta} \left[ \sum_{t=1}^{T} \hat{A}_t \cdot \log \pi_\theta(x_t) \right],
    \label{eq:mopd_loss}
\end{equation}
with $\Delta = 5$ and $\hat{A}_t$ detached from the gradient path; Algorithm~\ref{alg:mopd} summarizes the loop. Compared to Stage 1, this dense signal assigns per-token rather than per-trajectory credit to accelerate convergence; it also bypasses group normalization, with the teacher likelihood providing the reference scale and clipping stabilizing rare tokens with sharp teacher--student disagreement. This on-policy process learns from student rollouts rather than teacher-generated sequences, avoiding the distribution mismatch that plagues offline sequence-level KD~\cite{opd,seqkd}.

Taken together, CoTAG trains $N$ specialists with GRPO, and fuses them with per-token distillation. Every policy update in both stages is computed entirely decoder-free in the code space, the policy's native output space.

%% file: sec/4_experiments.tex
\section{Experiments}
\label{sec:experiments}

\begin{table}[t]
\centering
\caption{\textbf{The specialist matrix.} Each specialist is trained with a single code-space reward. The HPS specialist is the Render-Free GRPO model of Table~\ref{tab:main_results}. \textbf{Bold}: best per column. }
\vspace{-3mm}
\label{tab:specialist}
\resizebox{\linewidth}{!}{
\begin{tabular}{lccccc}
\toprule
\textbf{Specialist} & \textbf{HPSv2$\uparrow$} & \textbf{DPG$\uparrow$} & \textbf{GenEval$\uparrow$} & \textbf{LongText$\uparrow$} & \textbf{OneIG$\uparrow$} \\
\midrule
SFT baseline & 0.298 & 84.12 & 0.811 & 0.859 & 0.752 \\
\midrule
HPS & \textbf{0.311} & \textbf{85.49} & 0.841 & 0.857 & 0.752 \\
GenEval & 0.295 & 84.50 & \textbf{0.844} & 0.829 & 0.780 \\
OCR & 0.296 & 84.66 & 0.829 & \textbf{0.867} & \textbf{0.830} \\
\bottomrule
\end{tabular}
}   
\vspace{-7mm}
\end{table}

\subsection{Experimental Setup}
\label{sec:setup}
All experiments build upon UniAR-SFT~\cite{uniar}, which generates BSQ-encoded~\cite{bsq} visual codes and utilizes a frozen SD3~\cite{sd3} renderer to produce $1024{\times}1024$ images (upsampling the $512{\times}512$ grid that the 256-token BSQ codes encode). During render-free post-training, we update only the policy via full-parameter tuning. Both Stage-1 specialists and Render-Free GRPO train for 16{,}000 steps ($K=16$ rollouts/prompt), while the Stage-2 MOPD student trains for 1{,}000 steps with one-hot teacher routing. The Stage-2 MOPD mixture comprises ${\sim}42.6\text{k}$ domain-tagged BLIP3o-60k~\cite{blip3o} prompts (spanning general, OCR, and GenEval domains), while each Stage-1 specialist trains on its own domain's prompt pool (58{,}859 general prompts for HPS; Table~\ref{tab:training_data}). 
We distill code-space reward models once from SFT policy rollouts and score them with three pixel-space signals: HPSv2~\cite{hpsv2}, GenEval~\cite{geneval}, and OCR. 
Finally, we evaluate across five complementary benchmarks.
Appendix~\ref{subsec:suppl_setup} provides further details.

\subsection{Main Results}

\noindent\textbf{Code-Space GRPO vs Pixel-Space GRPO.}
Table~\ref{tab:main_results} compares Render-Free GRPO against the SFT baseline and pixel-space GRPO under identical hyperparameters; code-space GRPO surpasses pixel-space GRPO on the human-preference score it optimizes and on compositional accuracy (Table~\ref{tab:main_results}), confirming that standard GRPO transfers to the visual domain without adaptation and that the Code RM is an adequate stand-in for the pixel evaluator.

To test generalization beyond the BLIP3o-60k~\cite{blip3o} training prompts, we retrain both pipelines on ShareGPT-4o-Image~\cite{sharegpt} prompts, reusing the Code RM unchanged, along with a Render-Free variant trained on the GenEval reward. The transfer results in Table~\ref{tab:main_results} show that the RM distilled on BLIP3o-60k rollouts remains effective on its optimized dimensions under the prompt-distribution shift, with the OneIG decline running in the same direction as the pixel-space baseline, driven by the joint effect of single-objective training and the ShareGPT-4o prompt distribution.

\noindent\textbf{The Specialist Matrix.}
Table~\ref{tab:specialist} evaluates single-reward specialists across five benchmarks and reveals uneven capability profiles. 
Each specialist attains the best score on its own dimension but shows mixed results elsewhere, with GenEval and HPS specialists losing on text rendering. 
No single reward improves across the board, which motivates fusing the objectives into one policy.

\begin{table}[t]
\centering
\caption{\textbf{Code-Space MOPD results.} All methods use mixed rewards. \textbf{Bold}: best per column; \textit{\color{black!60}italic}: second best; \textcolor{red}{red percentages}: improvement of Code-Space MOPD over the SFT baseline. }
\vspace{-3mm}
\label{tab:mopd}
\resizebox{\linewidth}{!}{
\begin{tabular}{lccccc}
\toprule
\textbf{Method} & \textbf{HPSv2$\uparrow$} & \textbf{GenEval$\uparrow$} & \textbf{LongText$\uparrow$} & \textbf{DPG$\uparrow$} & \textbf{OneIG$\uparrow$} \\
\midrule
SFT baseline & 0.298 & 0.811 & 0.859 & 84.12 & 0.752 \\
\midrule
\multicolumn{6}{l}{\textit{\color{black!45}Rendering required}} \\
Render Mixed GRPO & 0.307 & \textit{\color{black!60}0.834} & 0.849 & 84.43 & 0.732 \\
AR-DPO~\cite{ardpo} & \textbf{0.315} & 0.800 & \textit{\color{black!60}0.862} & \textit{\color{black!60}85.40} & \textit{\color{black!60}0.806} \\
BoN-SFT~\cite{raft} & 0.301 & 0.826 & 0.859 & 84.75 & 0.770 \\
\midrule
\multicolumn{6}{l}{\textit{\color{black!45}Render-free}} \\
SeqKD~\cite{seqkd,seqkd2016}  & 0.303 & 0.815 & 0.854 & 84.59 & 0.774 \\
Render-free Mixed GRPO & 0.307 & \textbf{0.836} & 0.837 & 84.36 & 0.791 \\
\midrule
\multicolumn{6}{l}{\textit{\color{black!45}CoTAG (Ours)}} \\
\rowcolor{black!8} Code-Space MOPD & \textit{\color{black!60}0.310}~{\color{red}\scriptsize(+4.0\%)} & \textit{\color{black!60}0.834}~{\color{red}\scriptsize(+2.8\%)} & \textbf{0.873}~{\color{red}\scriptsize(+1.6\%)} & \textbf{85.57}~{\color{red}\scriptsize(+1.7\%)} & \textbf{0.812}~{\color{red}\scriptsize(+8.0\%)} \\
\bottomrule
\end{tabular}
}
\vspace{-4mm}
\end{table}

\begin{table}[t]
\centering
\caption{\textbf{Single-specialist cost by reward domain}.}
\vspace{-3mm}
\label{tab:specialist_cost}
\resizebox{\linewidth}{!}{
\begin{tabular}{lccc}
\toprule
\textbf{Reward} & \textbf{RM distill (100 Epochs)} & \textbf{Code-Space GRPO (16{,}000 Steps)} & \textbf{Total} \\
\midrule
HPS & $22.2$ h & $50.3$ h & $72.5$ h \\
OCR & $4.8$ h & $47.1$ h & $51.9$ h \\
GenEval & $1.5$ h & $44.8$ h & $46.3$ h \\
\bottomrule
\end{tabular}
}
\vspace{-7mm}
\end{table}

\begin{figure*}[t]
\centering
\includegraphics[width=\textwidth]{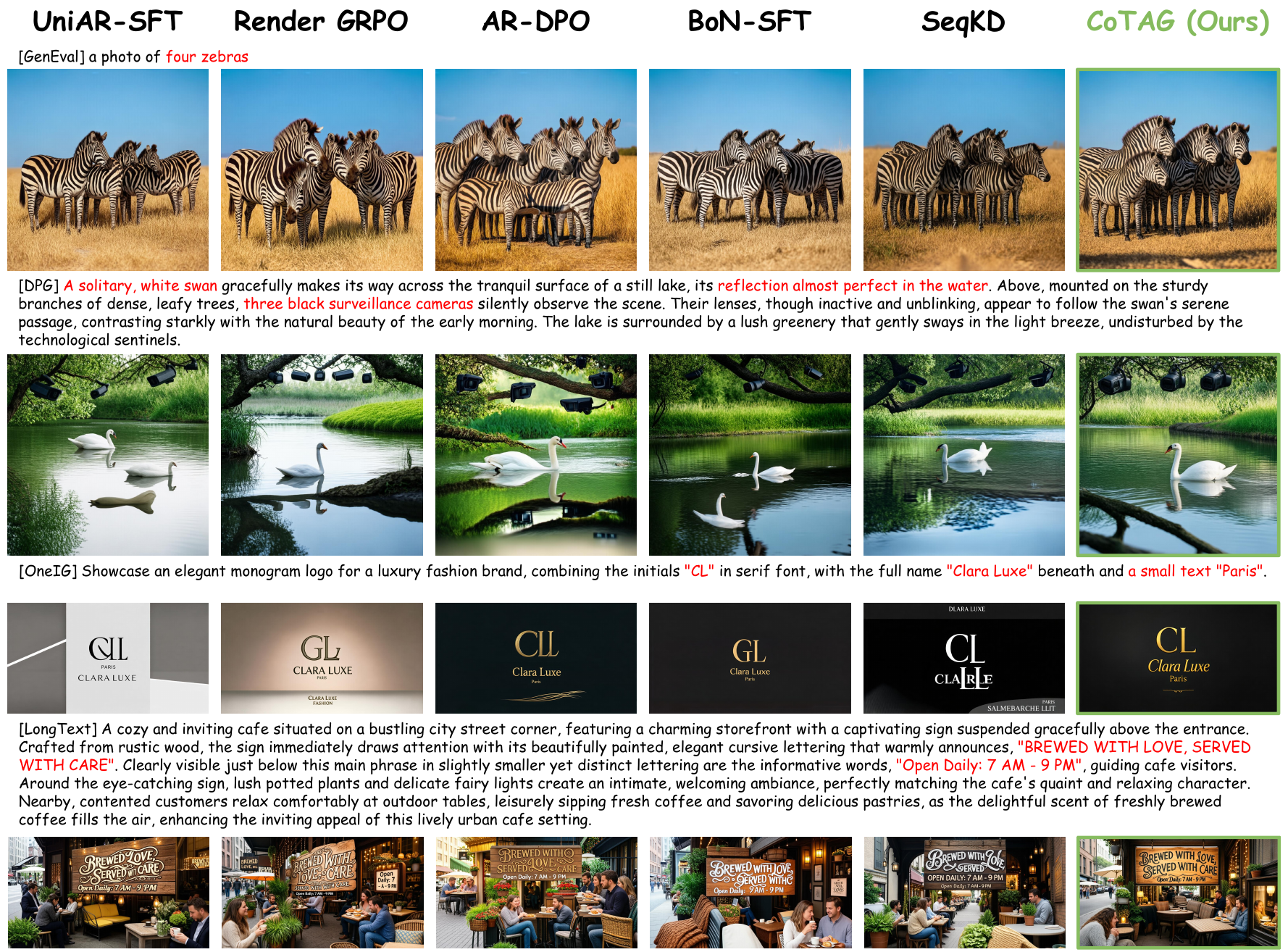}
\vspace{-7mm}
\caption{\textbf{Qualitative comparison.} Evaluation samples from various benchmarks.}
\label{fig:qualitative}
\vspace{-6mm}
\end{figure*}

\noindent\textbf{Code-Space MOPD.}
Table~\ref{tab:mopd} evaluates Code-Space MOPD against the full baseline suite, grouped by whether the method requires rendering during training. Code-Space MOPD lifts every dimension simultaneously over the SFT baseline, combining the strengths of the specialists it distills, and the simpler fusion baselines do not reach the same balance across dimensions. The student reaches balanced quality above the SFT baseline in all five dimensions after only a small fraction of the steps used by reward-based GRPO, consistent with dense per-token credit rather than one scalar per trajectory. Baseline implementation details are in Appendix~\ref{subsec:suppl_baseline}. Figure~\ref{fig:qualitative} complements the benchmark scores with qualitative results on evaluation samples from four benchmarks. Across GenEval, DPG, OneIG, and LongText, CoTAG follows the prompt more faithfully and renders text better than the other post-training methods.

\begin{figure}[t]
\centering
\includegraphics[width=\linewidth]{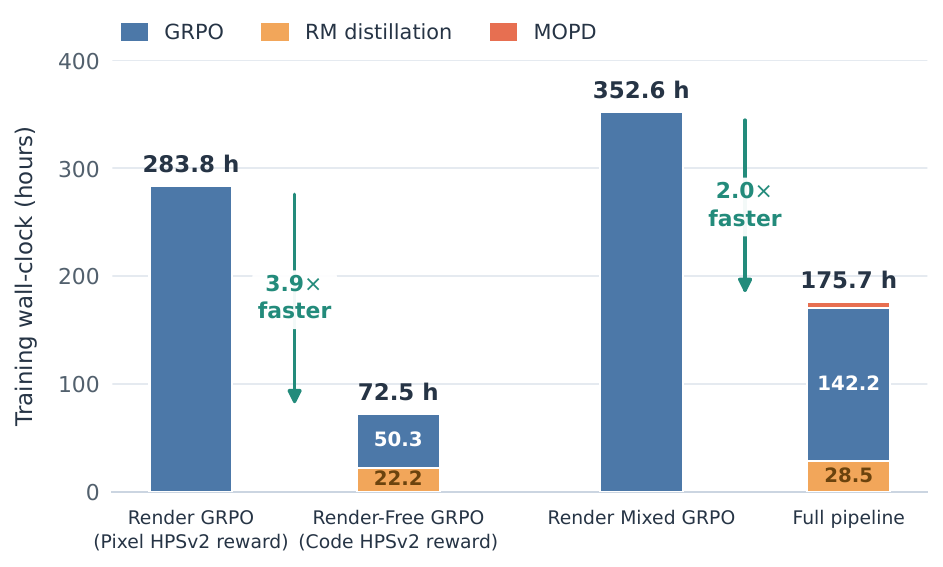}
\vspace{-8mm}
\caption{\textbf{Training time comparisons.} \textbf{(1) Left:} A single-reward specialist---Pixel-reward Render GRPO vs.\ RM distillation $+$ Code-reward Render-Free GRPO. \textbf{(2) Right:} Mixed-reward training---Render Mixed GRPO with three pixel rewards vs.\ Three RM distillations $+$ Three Render-Free GRPO for specialists $+$ Code-Space MOPD.}
\vspace{-7mm}
\label{fig:cost}
\end{figure}

\noindent\textbf{Cost Analysis.}
All experiments are measured on the production runs $8{\times}$ H20 with $K{=}16$. 
Figure~\ref{fig:cost} contrasts the two matched settings. 
Training a single specialist against the same HPSv2 reward is $3.9\times$ faster in code space, even though our pipeline charges the full one-time RM distillation, and the complete three-specialist-plus-fusion pipeline costs half of what the pixel baseline needs just to mix the three rewards into one scalar. Fusion itself is nearly free: the MOPD stage takes $5$ h, under $3\%$ of the whole pipeline.
Table~\ref{tab:specialist_cost} decomposes the specialist stage. The shared GRPO loop dominates the specialist stage and varies little across domains, while RM distillation scales with the amount of labeled rollout data. Adding a new reward domain therefore costs a predictable $\approx$50 h, independent of how many domains already participate.

%% file: sec/5_conclusion.tex
\section{Conclusion}
\label{sec:con:conclusion}

We brought LLM-style post-training into the discrete code space of AR image generation: Code-Space RMs, distilled once from SFT rollouts and admitted by a rank-fidelity criterion, let standard GRPO train directly on visual codes at $3.9\times$ faster speed, while Code-Space MOPD fuses complementary specialists into one balanced policy via dense per-token distillation in a fraction of the RL steps. Because both stages operate on text tokens and BSQ codes alone, the decoder, as the dominant cost and latency bottleneck, is decoupled from training, and the framework extends to any reward that can score rendered rollouts.

\noindent\textbf{Limitations and future directions.} The distilled reward models inherit the coverage of their pixel-space teachers, and single-reward transfer shows a seesaw between covered and uncovered dimensions, making it natural to refresh or extend the teacher pool via the offline renderer. One-hot teacher routing assumes domain-tagged prompts, and validation beyond a single 9B backbone remains future work.

%% file: sec/6_llm_usage.tex
\section*{LLM Usage Statement}
The authors take full responsibility for all submitted content, regardless of any LLM or AI tool use.

The full manuscript, or major parts of it, was not given to any LLM provider to obtain reviewer-style feedback.

LLM-based coding assistants were used in the preparation of this work, namely Codex, Claude Code, and Qoder, powered by the models GPT-6.1-sol, Claude-Opus-4.6, and GLM-5.3. Across all parts of the work listed below, the highest level of involvement was \emph{Assist}, the lowest of the three levels (Agent $>$ Generate $>$ Assist), meaning editing or refining author-produced content; the authors also checked and verified all results. The parts of the paper and research affected are:
\begin{itemize}
    \item Writing and editing text (language, restructuring, drafting prose);
    \item Related work and citations;
    \item Code and implementation;
    \item Experiments: design, execution, and analysis of results;
    \item Figures, diagrams, and visual material;
    \item Data: synthetic data, dataset creation, and annotation;
    \item Research ideas, hypotheses, claims, or conclusions.
\end{itemize}

%% file: sec/X_suppl.tex
\clearpage
\appendix

\twocolumn[{%
    \centering
    \Large
    \textbf{\thetitle}\\
    \vspace{0.5em}Appendix\\
    \vspace{1.0em}
}]

\noindent\textbf{Overview.} This appendix complements the main paper with additional experimental details, analyses, and results:
\begin{itemize}
    \item \textbf{\cref{sec:suppl_details}}: Additional Experimental Details: Full Calibration Studies, Detailed Experimental Setup and Baseline Implementations.
    \item \textbf{\cref{sec:suppl_compute}}: Compute Budget Analysis.
    \item \textbf{\cref{sec:suppl_specialist}}: Extended Specialist Matrix.
    \item \textbf{\cref{sec:suppl_qualitative}}: More Qualitative Results.
    \item \textbf{\cref{sec:suppl_trajectory}}: Training Dynamics.
\end{itemize}

\section{Additional Experimental Details}
\label{sec:suppl_details}

\subsection{Full Calibration Studies}
\label{subsec:suppl_calibration}
\noindent\textbf{Full Calibration Metrics.} 
We validate the rank-fidelity analysis on a held-out calibration set of $2{,}000$ HPS-domain prompts drawn from the general BLIP3o-60k subsets, with $K{=}4$ candidate codes each (the group size of the labeled rollout data; GRPO training uses $K{=}16$). 
The reference is the pixel score recorded at labeling time, an independent decode draw, while the pixel scoring rule averages over 20 fresh re-decodings of the same code candidates, so no scoring rule is evaluated against a reference that includes its own draw. 
Every scoring rule is evaluated on the same candidates under the same reference. All estimates are reported with 95\% confidence intervals, obtained by resampling the $2{,}000$ prompts with replacement $2{,}000$ times, holding both scoring rules to the same resampled prompts, and taking the $2.5\%$ and $97.5\%$ percentiles of the recomputed estimates. The interval measures how much the estimate could vary if the calibration prompts were drawn anew, so a paired difference whose interval excludes zero is not explained by prompt sampling noise. 
The admission criterion holds: single-decode pixel scoring, averaged over the 20 decode draws, attains $\widehat{\rho}_{\mathrm{pg}}^{\mathrm{pixel}} = 0.7484$, with a 95\% confidence interval ranging from $0.7379$ to $0.7591$; the Code RM attains $0.8876$, with a confidence interval ranging from $0.8788$ to $0.8959$; and the paired difference is $+0.1392$, with a confidence interval ranging from $0.1277$ to $0.1505$. The remaining observations match the error-structure predictions. Repeated decoding flips the reward ordering of two candidates $68.8\%$ of the time, while the Code RM's zero re-decode flips follow from determinism given the codes and establish repeatability rather than discrimination. Candidate discrimination is established by rank correlation and sign agreement. 
For the Code RM, $98.0\%$ of the prediction-error variance is prompt-level bias, which the component group normalization removes. On the score-space side, the direction gaps of the two scoring rules are statistically indistinguishable ($0.293$ vs $0.292$, both equal to the reference's own gap), so the advantage-error difference is consistent with being carried by the rank term: the Code RM reproduces the reference advantage signs on $92.2\%$ of candidates versus $83.6\%$ for single-decode pixel scoring, its relative advantage error is half as large ($0.248$ vs $0.483$), with an advantage cosine of $0.9422$ vs $0.8124$, and the triangle bound holds in every group (zero violations). Table~\ref{tab:calibration_full} summarizes.

\begin{table}[t]
\centering
\caption{\textbf{Full calibration metrics.} Single-decode pixel scoring vs. the Code RM on the same candidates under the same reference. Diff is the paired difference. \textbf{Bold}: better side per row.}
\vspace{-3mm}
\label{tab:calibration_full}
\resizebox{\linewidth}{!}{
\begin{tabular}{lccc}
\toprule
\textbf{Metric} & \textbf{Pixel} & \textbf{Code RM} & \textbf{Diff} \\
\midrule
Spearman $\rho_{\mathrm{pg}}$ & 0.7484 & \textbf{0.8876} & $+0.1392$ \\
Advantage sign agreement & 0.8364 & \textbf{0.9215} & $+0.0851$ \\
Advantage cosine & 0.8124 & \textbf{0.9422} & $+0.1298$ \\
Relative advantage error$\downarrow$ & 0.4833 & \textbf{0.2476} & $-0.2357$ \\
Direction gap $d(\hat{\mathbf{r}})$ & 0.2922 & 0.2934 & $+0.0012$ \\
Direction gap $d(\mathbf{y})$ & 0.2923 & 0.2923 & --- \\
Re-decode ordering flips$\downarrow$ & 68.8\% & \textbf{0} & --- \\
Prompt-level bias share & --- & 98.0\% & --- \\
Triangle-bound violations & 0 & 0 & --- \\
\bottomrule
\end{tabular}}
\vspace{-4mm}
\end{table}

\noindent\textbf{Per-Domain Rank Fidelity.}
The rank-fidelity comparison extends beyond HPSv2 to the OCR and GenEval domains, under the same protocol (20 repeated decodings per candidate, manifest reference, complete-group analysis; 2{,}000 prompt groups for OCR and all 818 usable groups for GenEval). Table~\ref{tab:domain_rho} shows that single-decode pixel scoring is noisier in these domains than for HPSv2. For OCR, it drops to $\widehat{\rho}_{\mathrm{pg}}=0.4749$, since its reward is a string-edit metric over OCR outputs. The Code RM keeps high rank fidelity in all three domains, so it beats the pixel scoring path it replaces everywhere.

\begin{table}[t]
\centering
\caption{\textbf{Per-domain rank fidelity.} Single-decode pixel scoring vs the Code RM (per-group Spearman $\widehat{\rho}_{\mathrm{pg}}$). Values are computed on the audit subsets. \textbf{Bold}: better side per row.}
\vspace{-3mm}
\label{tab:domain_rho}
\resizebox{0.5\linewidth}{!}{
\begin{tabular}{lcc}
\toprule
\textbf{Domain} & \textbf{Pixel} & \textbf{Code RM} \\
\midrule
HPSv2 & 0.7484 & \textbf{0.8876} \\
OCR & 0.4749 & \textbf{0.9029} \\
GenEval & 0.7337 & \textbf{0.8659} \\
\bottomrule
\end{tabular}}
\vspace{-5mm}
\end{table}

\subsection{Detailed Experimental Setup}
\label{subsec:suppl_setup}
\noindent\textbf{Architecture \& Training Hyperparameters.} 
In UniAR-SFT~\cite{uniar}, the BSQ~\cite{bsq} encoder represents each $512{\times}512$ image as 256 tokens before the frozen SD3~\cite{sd3} renderer converts them into $1024{\times}1024$ pixels. For all Stage-1 specialists and Render-Free GRPO runs, we use a learning rate of $5{\times}10^{-6}$, a KL coefficient of $\beta = 0.1$, and a rollout temperature of $1.0$. The Stage-2 MOPD student shares the same optimizer settings and uses a clipping threshold of $\Delta = 5$. All training processes are conducted on $8{\times}$ H20 GPUs with DeepSpeed ZeRO-2 settings. 

\noindent\textbf{Code RM Architecture \& Distillation.}
Each Code RM is a standalone transformer trained from scratch rather than a fine-tuned UniAR backbone. The input sequence concatenates the prompt text tokens with the rollout BSQ codes: each code is flattened across its level, spatial-merge, and BSQ dimensions and projected into the model width by a linear layer; text and visual tokens carry learned positional and type embeddings, and a \texttt{[CLS]} token is prepended. A pre-LayerNorm transformer encoder (16 layers, hidden size 2048, feed-forward width 8192, $\sim$1.13B parameters) processes the sequence, and a per-reward linear head on the final \texttt{[CLS]} representation predicts the scalar score.

The distillation data are SFT-policy rollouts on the BLIP3o-60k domain prompt sets, four rollouts per prompt, each decoded once at $1024{\times}1024$ and scored by the corresponding pixel-space evaluator. The labeled sets comprise ${\sim}173$k rollouts for the HPS RM, ${\sim}39$k for the OCR RM, and ${\sim}10$k for the GenEval RM. Training uses the pure ListNet objective: within each same-prompt rollout group, the cross-entropy between the teacher-score softmax and the model-score softmax, optimized for 100 epochs with learning rate $1{\times}10^{-4}$ and an effective batch of $32{\times}8$ rollouts across 8 GPUs, with 5\% of groups held out for validation. For GenEval, we adopt the 40-epoch checkpoint rather than the full 100-epoch budget in all downstream stages, and Fig.~\ref{fig:supp_rm_distillation} plots each RM up to the checkpoint adopted. To keep the large HPS set tractable, its RM trains on a freshly drawn random subset of prompt groups each epoch (groups are never split). At inference, the RM consumes only text tokens and BSQ codes, so scoring requires no renderer pass.

\begin{table}[t]
\centering
\caption{\textbf{Training data by stage and domain.} Rollout counts are per candidate; RM distillation uses 4 rollouts per prompt.}
\vspace{-3mm}
\label{tab:training_data}
\resizebox{0.95\linewidth}{!}{
\begin{tabular}{llcc}
\toprule
\textbf{Stage} & \textbf{Domain} & \textbf{Prompts} & \textbf{Rollouts} \\
\midrule
\multirow{3}{*}{RM distillation}
 & HPS & 43{,}352 & 173{,}408 \\
 & OCR & 9{,}856 & 39{,}424 \\
 & GenEval & 2{,}594 & 10{,}376 \\
\midrule
\multirow{3}{*}{Specialist GRPO}
 & HPS & 58{,}859 & --- \\
 & OCR & 9{,}999 & --- \\
 & GenEval & 2{,}594 & --- \\
\midrule
\multirow{3}{*}{MOPD student}
 & general $\rightarrow$ HPS & 30{,}000 & --- \\
 & OCR $\rightarrow$ OCR & 9{,}999 & --- \\
 & GenEval $\rightarrow$ GenEval & 2{,}594 & --- \\
\bottomrule
\end{tabular}}
\vspace{-5mm}
\end{table}

\medskip
\noindent\textbf{MOPD Teacher Routing.}
The teacher bank consists of the three Code-space GRPO specialists (HPS, OCR, GenEval) at their final 16{,}000-step checkpoints. Every training prompt in the domain-tagged ${\sim}42.6$k BLIP3o-60k mixture carries one of the three tags, and routing is one-hot on this tag: general prompts are guided by the HPS teacher, while OCR- and GenEval-tagged prompts are guided by their respective specialists, so each token position receives per-token guidance from exactly one teacher. The student trains for 1{,}000 steps on the same mixture with the settings above---30{,}000 general, 9{,}999 OCR, and 2{,}594 GenEval prompts (Table~\ref{tab:training_data}).

\medskip
\noindent\textbf{Dataset \& Evaluation.}
The 42{,}593 training prompts extracted from BLIP3o-60k~\cite{blip3o} consist of 30{,}000 general, 9{,}999 OCR, and 2{,}594 GenEval prompts: the general prompts draw from the BLIP3o-60k general subsets (human gestures, journeyDB, DALL-E 3, and GenEval-style rewrites), the OCR prompts from the OCR subset, and the GenEval prompts are constructed from COCO annotations in the GenEval task format, with its RM distilled against the continuous training-evaluator scores rather than the binary benchmark metric. During evaluation, all models use an inference temperature of $0.1$, a classifier-free guidance (CFG) scale of $2.5$, an output resolution of $1024{\times}1024$, and the frozen UniAR-SFT renderer. The training data differs by stage (Table~\ref{tab:training_data}): RM distillation uses four UniAR-SFT rollouts per prompt, each decoded once at $1024{\times}1024$ and scored by the corresponding pixel-space evaluator to serve as the ListNet teacher distribution, while each specialist trains on its own domain's prompts---the HPS specialist on ${\sim}58.9$k general prompts spanning the BLIP3o-60k general subsets. Because Code RMs are distilled from SFT-policy rollouts while specialists' policies drift during GRPO, we verify reward-path fidelity under policy drift with the monitoring callback in Fig.~\ref{fig:supp_grpo}.

\subsection{Baseline Implementations}
\label{subsec:suppl_baseline}
All five baselines share the UniAR-SFT initialization and BLIP3o-60k prompt pools and differ only in the training objective and the signals they require.

\medskip
\noindent\textbf{Render Mixed GRPO.}
We run standard GRPO with $K{=}16$ rollouts per prompt, using the same GRPO trainer as our pipeline. We render each rollout and score it with the three pixel-space rewards (HPSv2, GenEval, OCR), summed with equal weights. The domain-specific rewards return no signal outside their domain, so general prompts are effectively scored by HPSv2 alone, while OCR and GenEval prompts get HPSv2 plus their in-domain reward.

\medskip
\noindent\textbf{Render-free Mixed GRPO.}
We use identical trainer settings, but the rewards come from the distilled Code RMs without rendering. Instead of mixing the RMs into one scalar, we route each prompt by its task tag to exactly one Code RM (HPS by default, OCR and GenEval on their domains). Every GRPO group is then scored by a single RM, and the group-relative advantage normalization calibrates reward scales across RMs.

\medskip
\noindent\textbf{AR-DPO~\cite{ardpo}.}
Preference pairs are built offline from four SFT-policy rollouts per prompt over the domain-labeled rollout sets (57{,}486 general, 9{,}856 OCR, and 2{,}594 GenEval prompts; the RM-distillation set of Table~\ref{tab:training_data} is its filtered subset), each rendered and scored by the in-domain pixel reward (HPSv2 for general, OCR, or GenEval). The highest- and lowest-scoring rollouts form the chosen--rejected pair, and pairs with a margin below a minimum threshold or with identical code sequences are discarded, yielding ${\sim}70$k pairs. The policy is optimized with the standard DPO loss (sequence log-probabilities aggregated by sum, $\beta=0.1$, learning rate $5{\times}10^{-6}$, one epoch) against the frozen SFT reference.

\medskip
\noindent\textbf{BoN-SFT.}
We apply rejection-sampling fine-tuning in the style of RAFT~\cite{raft}. From the same four scored rollouts per prompt, we keep only the top-scoring sequence and fine-tune the policy on the selected codes with the standard cross-entropy objective. We set the learning rate to $1{\times}10^{-6}$ for one epoch. Data selection is performed once; the policy does not resample between rounds.

\medskip
\noindent\textbf{SeqKD.}
We implement offline sequence-level knowledge distillation following~\cite{seqkd,seqkd2016}. Teacher sequences are generated by the same three domain specialists that serve as the MOPD teacher bank, routed per prompt by task tag: one sequence per prompt at temperature $1.0$ without classifier-free guidance, produced directly in code space without any rendering or reward scoring. The student is then trained on these sequences with the standard cross-entropy objective. We set the learning rate to $1{\times}10^{-6}$ for one epoch.

\section{Compute Budget Analysis}
\label{sec:suppl_compute}
We complement the wall-clock comparison of the main paper with a full accounting for the single-reward HPS setting, measured on production runs on the same $8{\times}$H20 cluster with $K{=}16$.

\medskip
\noindent\textbf{Wall-clock.}
The pure training step takes 33.6\,s for Render GRPO versus 11.1\,s for Render-Free GRPO ($3.0\times$). Over the full 16{,}000 steps, the runs take 283.8\,h versus 63\,h ($4.5\times$)The render total includes the decode-server synchronization that render-mode training cannot avoid, but excludes evaluation. The render-free total includes its evaluation and monitoring callback, so we charge evaluation overhead only to our side. If we charge our pipeline its full one-time overhead (rollout labeling and Code-RM distillation), the first end-to-end run costs ${\sim}121$\,h versus 283.8\,h. Every later run that reuses the distilled RM saves 221\,h on the $8{\times}$H20 node. Across our experiments, we reused the RM in more than twenty runs, saving over 35{,}000 GPU-hours.

\medskip
\noindent\textbf{Reward-path FLOPs.}
To isolate why the savings arise, we instrument minimal reproductions of both training loops with per-module FLOP counters and cancel every shared component (policy rollout generation, the GRPO update, and the reference-model forward are bit-identical in both modes). The remaining reward path differs by five orders of magnitude. Scoring the $K{=}16$ rollouts costs $1.55{\times}10^{11}$ FLOPs per step with the Code RM, versus $9.35{\times}10^{16}$ with the SD3 renderer (28 denoising steps) plus HPSv2 scoring, bringing a $6{\times}10^{5}\times$ gap. The reward path is 0.0007\% of total step compute in code space but 79.9\% in pixel space, proving that decoding dominates the whole training computation. The whole-step FLOPs ratio is $4.98\times$, of the same order as the wall-clock ratios ($3.0\times$ per pure step, $4.5\times$ end-to-end). This confirms that the speedup is computational, not an artifact of the training harness.

\medskip
\noindent\textbf{Accounting notes.}
We count the render-free run's periodic HPSv2 monitoring (4 rollouts decoded every 10 steps for diagnostics) on our side. Re-running the counters under a second distributed configuration reproduces the measurements exactly. The gap between the $4.5\times$ end-to-end and $3.0\times$ pure-step speedups comes from renderer-server synchronization on the render side and the evaluation and monitoring callback on ours. The 28 sequential denoising steps cannot be amortized across the batch, so decoding is a latency problem as much as a compute problem.

\medskip
\noindent We keep the accounting deliberately conservative. The main paper's $3.9\times$ compares the render run's wall-clock (283.8\,h, including the unavoidable decode-server serving, excluding evaluation) against our stage cost with the one-time distillation charged (72.5\,h = 50.3\,h of pure training over 16{,}000 steps at a median 11.1\,s per step, plus 22.2\,h of distillation, also excluding evaluation). The $4.5\times$ here instead charges our side the evaluation and monitoring overhead (63\,h) while leaving the render side's evaluation out. The 121\,h first-run total further adds the one-time rollout labeling. Thus, every headline ratio is computed under an accounting that disadvantages our pipeline.

\begin{table}[t]
\centering
\caption{\textbf{Extended specialist matrix.} Specialists trained with a single code-space reward across nine reward domains. \textbf{Bold}: best per column. }
\vspace{-3mm}
\label{tab:extended_specialist}
\resizebox{\linewidth}{!}{
\begin{tabular}{lccccc}
\toprule
\textbf{Specialist} & \textbf{HPSv2$\uparrow$} & \textbf{DPG$\uparrow$} & \textbf{GenEval$\uparrow$} & \textbf{LongText$\uparrow$} & \textbf{OneIG$\uparrow$} \\
\midrule
SFT baseline & 0.298 & 84.12 & 0.811 & 0.859 & 0.752 \\
\midrule
HPS & \textbf{0.311} & \textbf{85.49} & 0.841 & 0.857 & 0.752 \\
OCR & 0.296 & 84.66 & 0.829 & \textbf{0.867} & \textbf{0.830} \\
GenEval & 0.295 & 84.50 & \textbf{0.844} & 0.829 & 0.780 \\
ImageReward & 0.302 & 85.15 & 0.826 & 0.855 & 0.715 \\
Aesthetic & 0.303 & 84.79 & 0.813 & 0.833 & 0.724 \\
PickScore & 0.302 & 84.28 & 0.822 & 0.843 & 0.645 \\
CLIPScore & 0.297 & 84.87 & 0.828 & 0.860 & 0.686 \\
SpectraReward & 0.298 & 84.66 & 0.821 & 0.861 & 0.752 \\
UnifiedReward & 0.302 & 84.09 & 0.838 & 0.842 & 0.771 \\
\bottomrule
\end{tabular}
}
\vspace{-5mm}
\end{table}

\section{Extended Specialist Matrix}
\label{sec:suppl_specialist}

Table~\ref{tab:extended_specialist} extends the specialist matrix of the main paper to nine reward domains, all trained with the Code RM described above. Every specialist is trained with a single code-space reward for 16{,}000 steps, entirely without rendering.

Two observations generalize beyond the three domains shown in the main paper. First, the framework is reward-agnostic: any pixel-space signal can be distilled into a code-space RM and used for render-free GRPO, spanning the aesthetic family (ImageReward, Aesthetic, PickScore, CLIPScore) and the VLM-judge signals (SpectraReward, UnifiedReward). Second, the seesaw pattern persists across all nine specialists. The aesthetic-family rewards largely duplicate the HPS signal by leaving HPSv2, GenEval, and DPG near the SFT level while hurting instruction following and text rendering (PickScore drops OneIG from $0.752$ to $0.645$). The VLM-judge signals are the most balanced of the additional domains, yet they still trade composition against preference, and none improves the profile across the board. This is precisely the property that motivates fusing complementary domains into a single policy and explains our choice of coverage: one aesthetic-preference signal (HPSv2), one text-rendering signal (OCR), and one composition signal (GenEval).

\section{More Qualitative Results}
\label{sec:suppl_qualitative}

\begin{figure*}[t]
\centering
\includegraphics[width=0.89\textwidth]{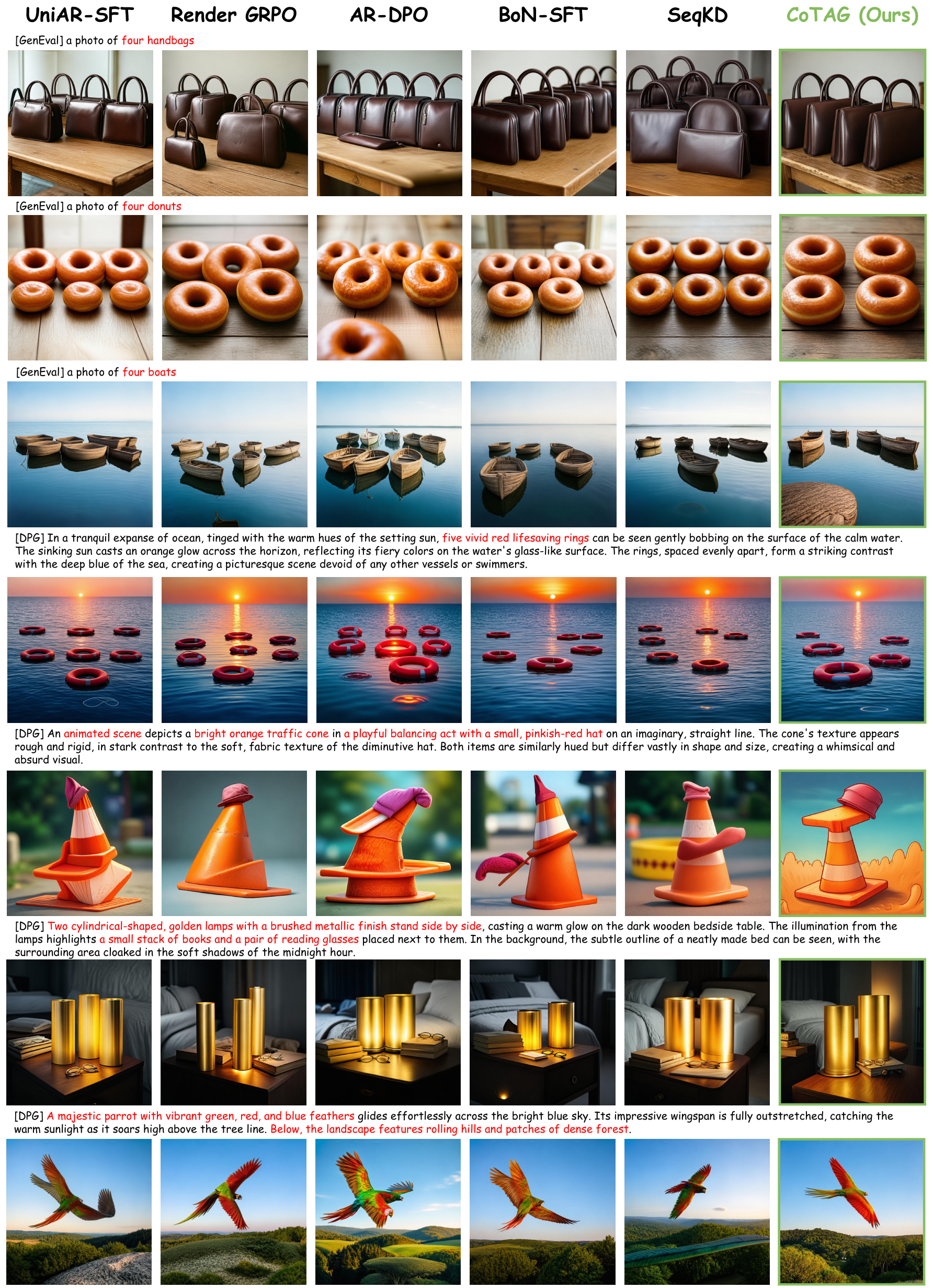}
\caption{\textbf{More qualitative results from the benchmark evaluations.}}
\label{fig:supp_qualitative_1}
\end{figure*}

\begin{figure*}[t]
\centering
\includegraphics[width=0.89\textwidth]{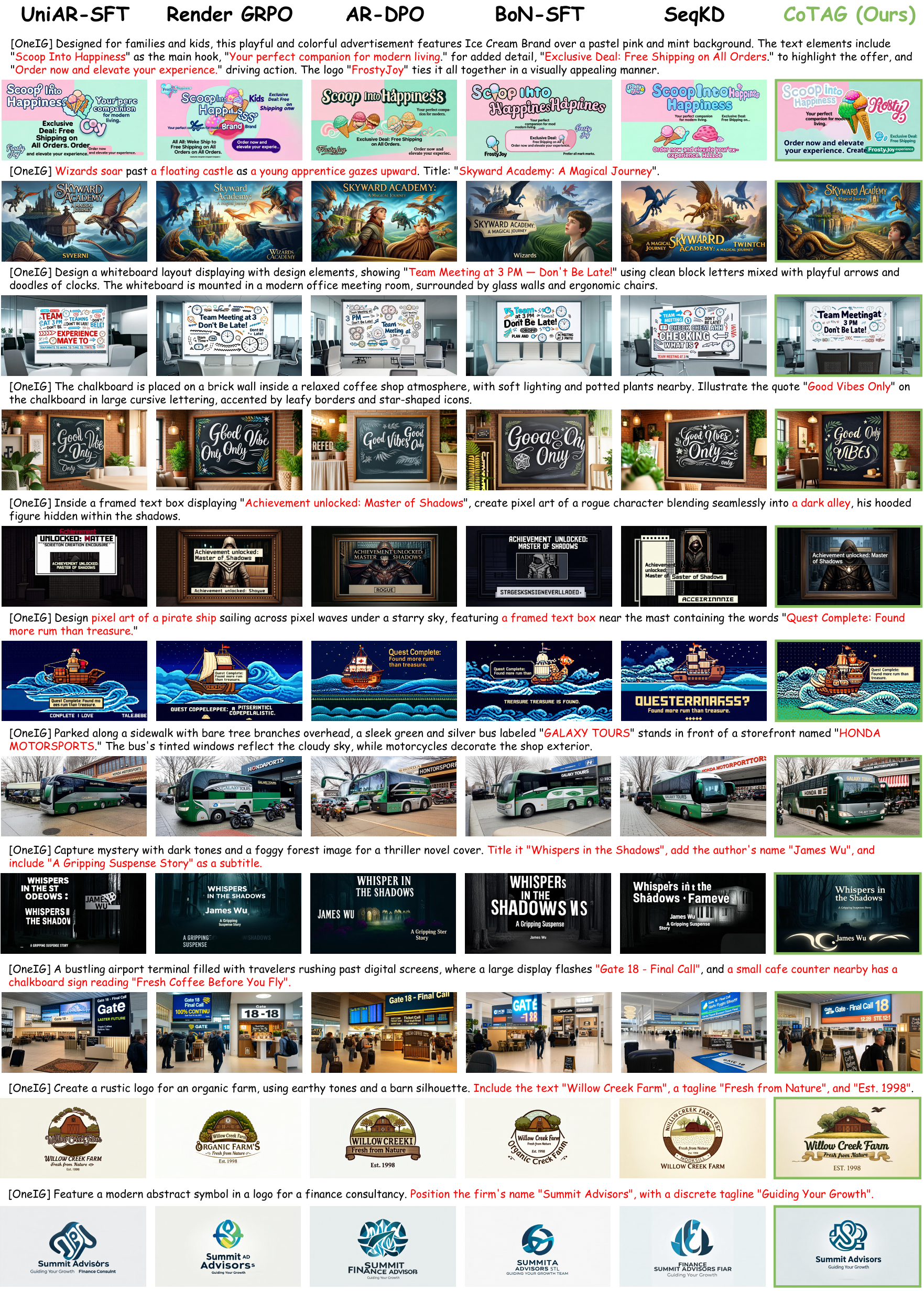}
\caption{\textbf{More qualitative results from the benchmark evaluations.}}
\label{fig:supp_qualitative_2}
\end{figure*}

\begin{figure*}[t]
\centering
\includegraphics[width=0.89\textwidth]{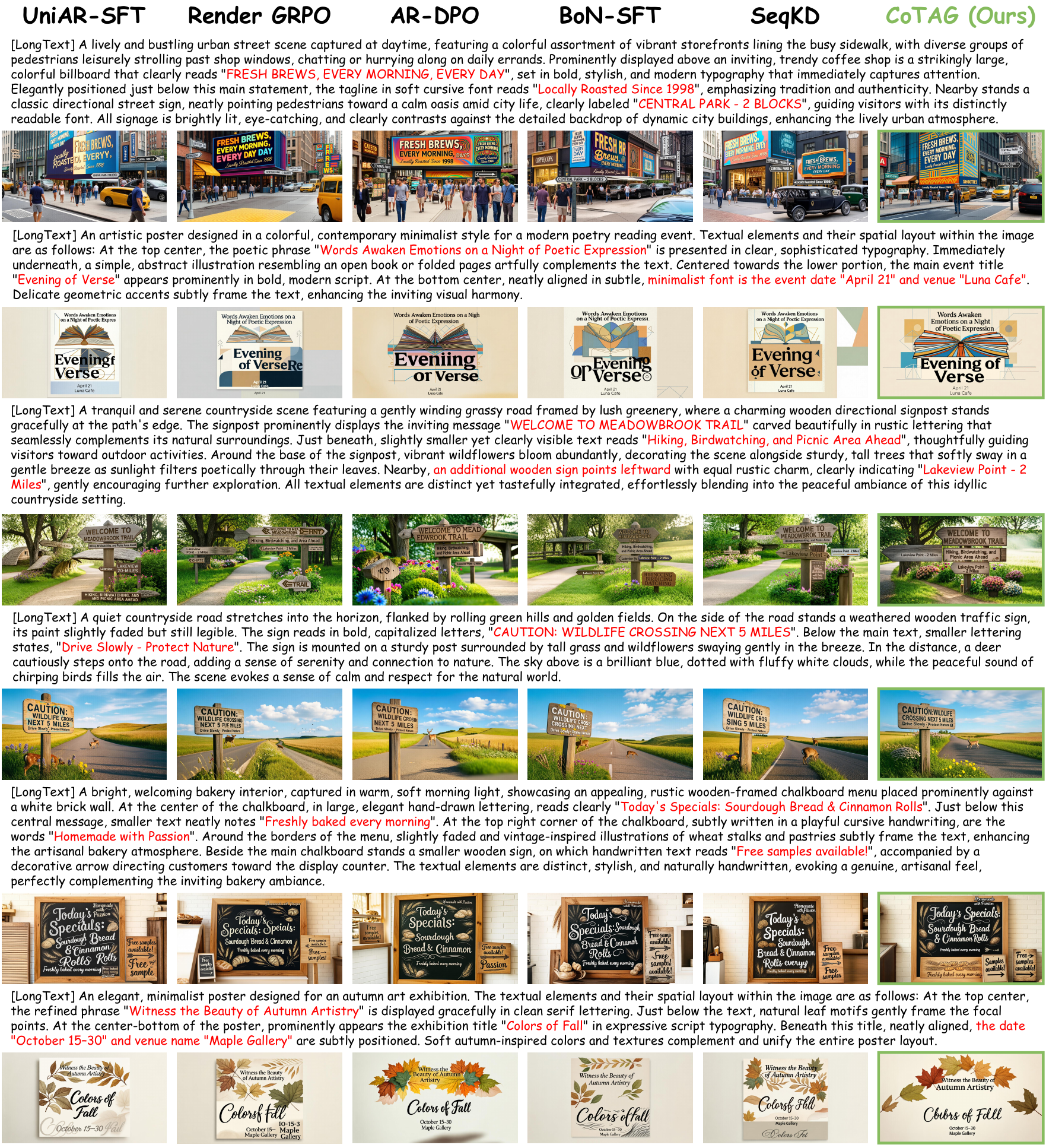}
\caption{\textbf{More qualitative results from the benchmark evaluations.}}
\label{fig:supp_qualitative_3}
\end{figure*}

Figures~\ref{fig:supp_qualitative_1}, \ref{fig:supp_qualitative_2}, and \ref{fig:supp_qualitative_3} present additional qualitative results drawn from the evaluation samples of the GenEval, DPG, OneIG, and LongText benchmarks, following the curated comparison in the main paper. Across these samples, CoTAG follows the prompt more faithfully and renders text more accurately than the other post-training methods, consistent with the benchmark-level observations.

\section{Training Dynamics}
\label{sec:suppl_trajectory}

\begin{figure*}[t]
\centering
\includegraphics[width=0.8\textwidth]{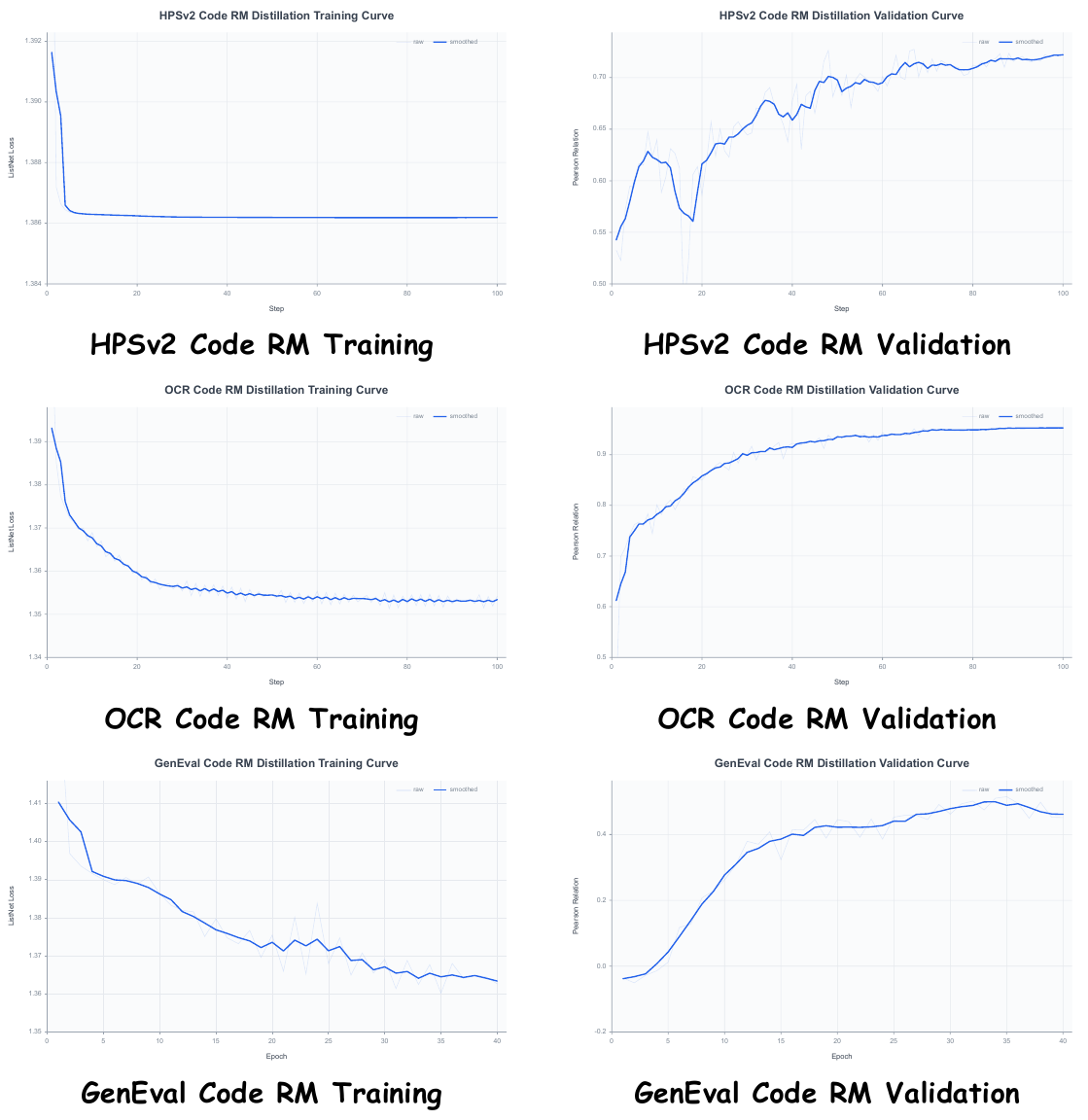}
\vspace{-3mm}
\caption{\textbf{Code RM distillation dynamics.} ListNet training loss (left) and validation Pearson correlation against the pixel-space teacher scores (right) for the HPS, OCR, and GenEval Code RMs.}
\label{fig:supp_rm_distillation}
\end{figure*}

\medskip
\noindent\textbf{RM Distillation.}
Figure~\ref{fig:supp_rm_distillation} shows the distillation dynamics of the three Code RMs, containing the ListNet training loss and the validation Pearson correlation between predicted and teacher scores, logged per epoch. All three RMs converge within the budget.

\begin{figure*}[t]
\centering
\includegraphics[width=0.8\textwidth]{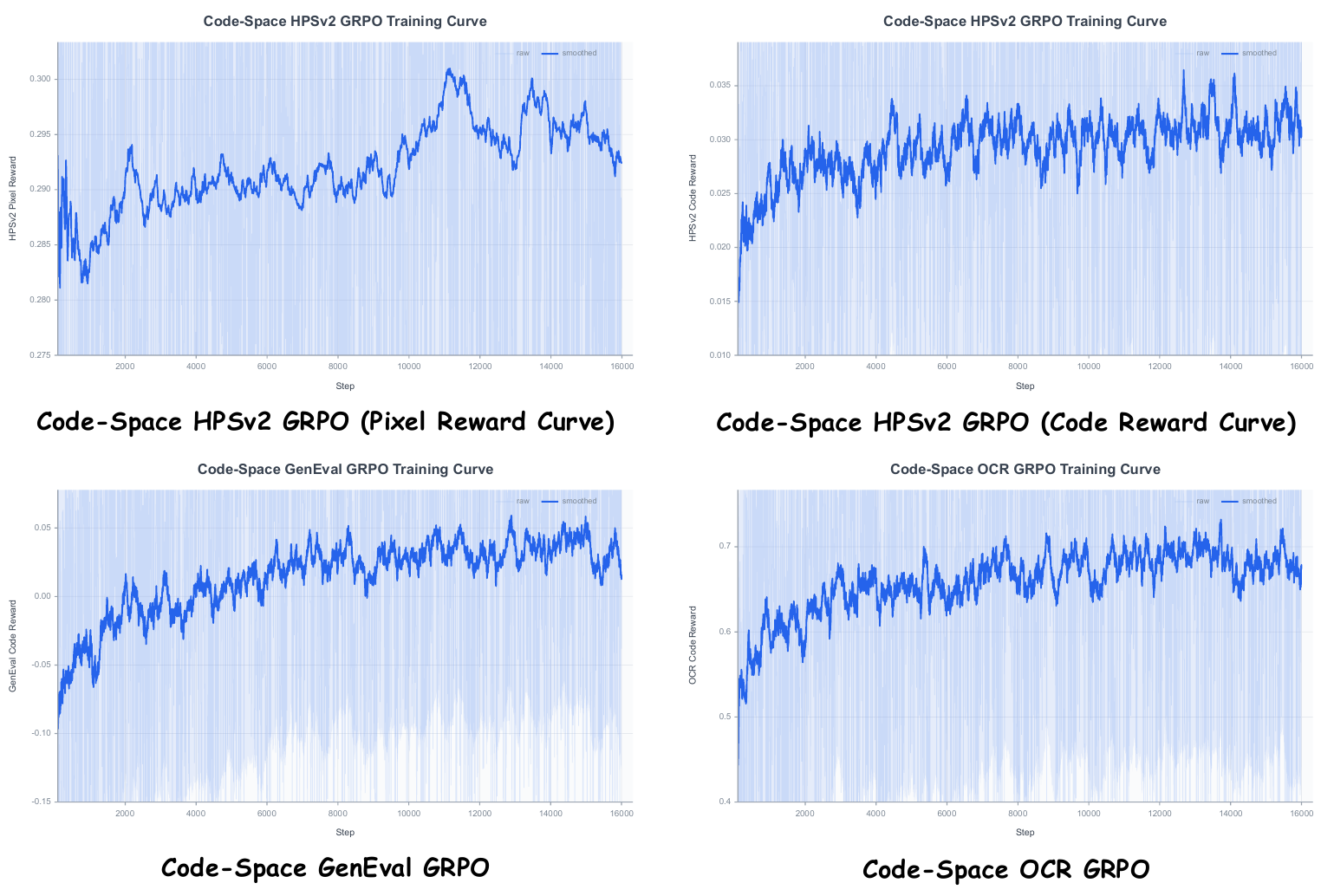}
\vspace{-3mm}
\caption{\textbf{Render-free specialist GRPO reward dynamics.} Top left: real pixel-space HPSv2 score recorded by the monitoring callback (every 10 steps, 4 rollouts decoded at $512{\times}512$ and scored by the original evaluator). Other panels: the code-space reward optimized by the HPS, GenEval, and OCR specialists. Raw curves in light blue, smoothed trends in dark blue.}
\label{fig:supp_grpo}
\end{figure*}

\medskip
\noindent\textbf{Code-GRPO.}
Figure~\ref{fig:supp_grpo} shows the reward dynamics of the render-free specialist GRPO runs. The top-left panel is the \emph{real} pixel-space HPSv2 curve, recorded by a monitoring callback rather than the training reward. Every 10 steps, 4 rollouts are decoded at the model's native $512{\times}512$ resolution and scored by the original HPSv2 evaluator, with the decoded images archived per step. The panel also serves as a running calibration check: the real HPSv2 score rises in lockstep with the Code RM reward throughout training, confirming that the distilled reward remains faithful under policy drift. The remaining three panels show the Code RM reward actually optimized by each specialist. This is the same monitoring callback whose cost is charged to our side in the compute accounting. The training curves show that all three rewards increase during training.

\begin{figure*}[t]
\centering
\includegraphics[width=0.6\textwidth]{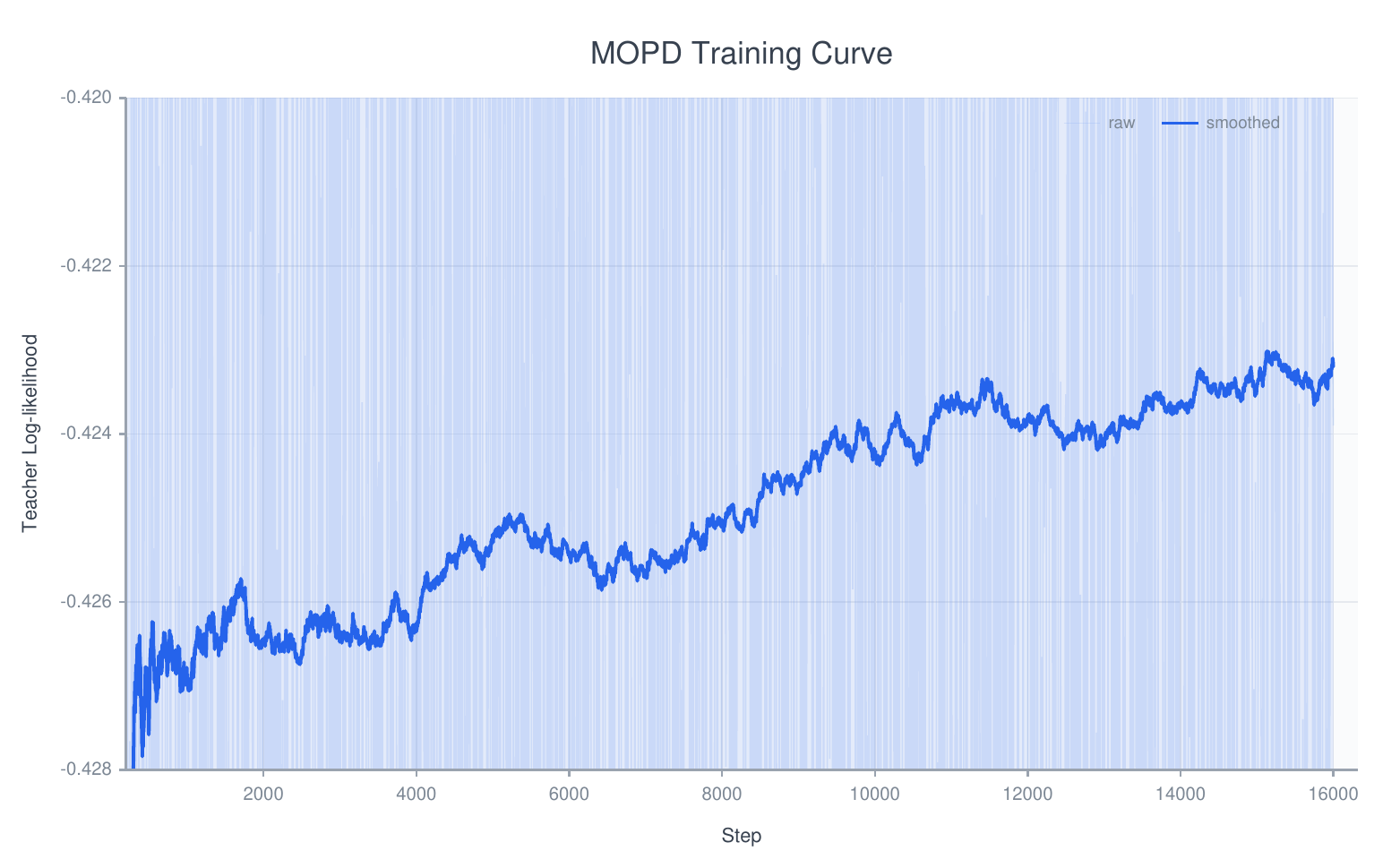}
\vspace{-3mm}
\caption{\textbf{Code-Space MOPD training dynamics.} Teacher log-likelihood over training steps; raw per-batch values in light blue, smoothed trend in dark blue. The run trains to 16{,}000 steps; the reported student is its 1{,}000-step checkpoint.}
\label{fig:supp_mopd}
\end{figure*}

\medskip
\noindent\textbf{Code-MOPD.}
Figure~\ref{fig:supp_mopd} shows the teacher log-likelihood over the Code-Space MOPD training run. The smoothed trend rises steadily while remaining smooth relative to the raw per-batch variance, indicating that the student improves its fit to the fused teacher guidance without destabilizing---consistent with the dense per-token credit and reference-free KL shaping described in the method section.

%% file: main.bib
@String(arXiv= {arXiv preprint})

@string{CVPR = "{Proc. IEEE Conf. Comp. Vis. Patt. Recogn.}"}

@string{ICCV = "{Proc. IEEE Int. Conf. Comp. Vis.}"}

@string{ICML = "{Proc. Int. Conf. Mach. Learn.}"}

@string{ICLR = "{Proc. Int. Conf. Learn. Representations}"}

@string{EMNLP = "{Proc. Conf. Empirical Methods in Natural Language Processing}"}

@inproceedings{listnet,
  title={Learning to rank: from pairwise approach to listwise approach},
  author={Cao, Zhe and Qin, Tao and Liu, Tie-Yan and Tsai, Ming-Feng and Li, Hang},
  booktitle={ICML},
  year={2007}
}

@article{geneval,
  title={Geneval: An object-focused framework for evaluating text-to-image alignment},
  author={Ghosh, Dhruba and Hajishirzi, Hannaneh and Schmidt, Ludwig},
  journal={NeurIPS},
  year={2023}
}

@article{dpgbench,
  title={ELLA: Equip Diffusion Models with LLM for Enhanced Semantic Alignment},
  author={Hu, Xiwei and Wang, Rui and Fang, Yixiao and Fu, Bin and Cheng, Pei and Yu, Gang},
  journal={arXiv preprint arXiv:2403.05135},
  year={2024}
}

@inproceedings{clipscore,
  title={CLIPScore: A Reference-free Evaluation Metric for Image Captioning},
  author={Hessel, Jack and Holtzman, Ari and Forbes, Maxwell and Le Bras, Ronan and Choi, Yejin},
  booktitle={EMNLP},
  year={2021}
}

@article{pickscore,
  title={Pick-a-pic: An open dataset of user preferences for text-to-image generation},
  author={Kirstain, Yuval and Polyak, Adam and Singer, Uriel and Matiana, Shahbuland and Penna, Joe and Levy, Omer},
  journal={NeurIPS},
  year={2023}
}

@article{llamagen,
  title={Autoregressive model beats diffusion: Llama for scalable image generation},
  author={Sun, Peize and Jiang, Yi and Chen, Shoufa and Zhang, Shilong and Peng, Bingyue and Luo, Ping and Yuan, Zehuan},
  journal={arXiv preprint arXiv:2406.06525},
  year={2024}
}

@article{var,
  title={Visual autoregressive modeling: Scalable image generation via next-scale prediction},
  author={Tian, Keyu and Jiang, Yi and Yuan, Zehuan and Peng, Bingyue and Wang, Liwei},
  journal={NeurIPS},
  year={2024}
}

@article{uniar,
  title={Unified Multimodal Autoregressive Modeling with Shared Context-Visual Tokenizer is Key to Unification},
  author={Peng, Wujian and Meng, Lingchen and Cai, Yuxuan and Zhuang, Xianwei and Yang, Yuhuan and Fang, Rongyao and Wu, Chenfei and Lin, Junyang and Wu, Zuxuan and Bai, Shuai},
  journal={ICML},
  year={2026}
}

@article{emu3,
  title={Emu3: Next-token prediction is all you need},
  author={Wang, Xinlong and Zhang, Xiaosong and Luo, Zhengxiong and Sun, Quan and Cui, Yufeng and Wang, Jinsheng and Zhang, Fan and Wang, Yueze and Li, Zhen and Yu, Qiying and others},
  journal={arXiv preprint arXiv:2409.18869},
  year={2024}
}

@inproceedings{vqgan,
  title={Taming transformers for high-resolution image synthesis},
  author={Esser, Patrick and Rombach, Robin and Ommer, Bjorn},
  booktitle={CVPR},
  year={2021}
}

@article{parti,
  title={Scaling autoregressive models for content-rich text-to-image generation},
  author={Yu, Jiahui and Xu, Yuanzhong and Koh, Jing Yu and Luong, Thang and Baid, Gunjan and Wang, Zirui and Vasudevan, Vijay and Ku, Alexander and Yang, Yinfei and Ayan, Burcu Karagol and others},
  journal={Transactions on Machine Learning Research},
  year={2022}
}

@inproceedings{magvit,
  title={Language model beats diffusion-tokenizer is key to visual generation},
  author={Yu, Lijun and Lezama, Jos{\'e} and Gundavarapu, Nitesh Bharadwaj and Versari, Luca and Sohn, Kihyuk and Minnen, David and Cheng, Yong and Gupta, Agrim and Gu, Xiuye and Hauptmann, Alexander G and others},
  booktitle={ICLR},
  year={2024}
}

@inproceedings{dalle1,
  title={Zero-shot text-to-image generation},
  author={Ramesh, Aditya and Pavlov, Mikhail and Goh, Gabriel and Gray, Scott and Voss, Chelsea and Radford, Alec and Chen, Mark and Sutskever, Ilya},
  booktitle={ICML},
  year={2021}
}

@article{dalle2,
  title={Hierarchical text-conditional image generation with clip latents},
  author={Ramesh, Aditya and Dhariwal, Prafulla and Nichol, Alex and Chu, Casey and Chen, Mark},
  journal={arXiv preprint arXiv:2204.06125},
  year={2022}
}

@inproceedings{muse,
  title={Muse: Text-to-image generation via masked generative transformers},
  author={Chang, Huiwen and Zhang, Han and Barber, Jarred and Maschinot, AJ and Lezama, Jose and Jiang, Lu and Yang, Ming-Hsuan and Murphy, Kevin and Freeman, William T and Rubinstein, Michael and others},
  booktitle={ICML},
  year={2023}
}

@article{mar,
  title={Autoregressive image generation without vector quantization},
  author={Li, Tianhong and Tian, Yonglong and Li, He and Deng, Mingyang and He, Kaiming},
  journal={NeurIPS},
  year={2024}
}

@inproceedings{infinity,
  title={Infinity: Scaling Bitwise AutoRegressive Modeling for High-Resolution Image Synthesis},
  author={Han, Jian and Liu, Jinlai and Jiang, Yi and Yan, Bin and Zhang, Yuqi and Yuan, Zehuan and Peng, Bingyue and Liu, Xiaobing},
  booktitle={CVPR},
  year={2025}
}

@article{mvar,
  title={M-var: Decoupled scale-wise autoregressive modeling for high-quality image generation},
  author={Ren, Sucheng and Yu, Yaodong and Ruiz, Nataniel and Wang, Feng and Yuille, Alan and Xie, Cihang},
  journal={arXiv preprint arXiv:2411.10433},
  year={2024}
}

@inproceedings{fluid,
  title={Fluid: Scaling autoregressive text-to-image generative models with continuous tokens},
  author={Fan, Lijie and Li, Tianhong and Qin, Siyang and Li, Yuanzhen and Sun, Chen and Rubinstein, Michael and Sun, Deqing and He, Kaiming and Tian, Yonglong},
  booktitle={ICLR},
  year={2025}
}

@article{emu35,
  title={Emu3.5: Native multimodal models are world learners},
  author={Cui, Yufeng and Chen, Honghao and Deng, Haoge and Huang, Xu and Li, Xinghang and Liu, Jirong and Liu, Yang and Luo, Zhuoyan and Wang, Jinsheng and Wang, Wenxuan and others},
  journal={arXiv preprint arXiv:2510.26583},
  year={2025}
}

@article{chameleon,
  title={Chameleon: Mixed-modal early-fusion foundation models},
  author={Team, Chameleon},
  journal={arXiv preprint arXiv:2405.09818},
  year={2024}
}

@inproceedings{janus,
  title={Janus: Decoupling visual encoding for unified multimodal understanding and generation},
  author={Wu, Chengyue and Chen, Xiaokang and Wu, Zhiyu and Ma, Yiyang and Liu, Xingchao and Pan, Zizheng and Liu, Wen and Xie, Zhenda and Yu, Xingkai and Ruan, Chong and others},
  booktitle={CVPR},
  year={2025}
}

@inproceedings{harmon,
  title={Harmonizing visual representations for unified multimodal understanding and generation},
  author={Wu, Size and Zhang, Wenwei and Xu, Lumin and Jin, Sheng and Wu, Zhonghua and Tao, Qingyi and Liu, Wentao and Li, Wei and Loy, Chen Change},
  booktitle={ICCV},
  year={2025}
}

@article{nexusgen,
  title={Nexus-gen: Unified image understanding, generation, and editing via prefilled autoregression in shared embedding space},
  author={Zhang, Hong and Duan, Zhongjie and Wang, Xingjun and Zhao, Yuze and Lu, Weiyi and Di, Zhipeng and Xu, Yixuan and Chen, Yingda and Zhang, Yu},
  journal={arXiv preprint arXiv:2504.21356},
  year={2025}
}

@article{unifluid,
  title={Unified autoregressive visual generation and understanding with continuous tokens},
  author={Fan, Lijie and Tang, Luming and Qin, Siyang and Li, Tianhong and Yang, Xuan and Qiao, Siyuan and Steiner, Andreas and Sun, Chen and Li, Yuanzhen and Zhu, Tao and others},
  journal={arXiv preprint arXiv:2503.13436},
  year={2025}
}

@inproceedings{bsq,
  title={Image and video tokenization with binary spherical quantization},
  author={Zhao, Yue and Xiong, Yuanjun and Kr{\"a}henb{\"u}hl, Philipp},
  booktitle={ICLR},
  year={2025}
}

@InProceedings{sd3,
  title = 	 {Scaling Rectified Flow Transformers for High-Resolution Image Synthesis},
  author =       {Esser, Patrick and Kulal, Sumith and Blattmann, Andreas and Entezari, Rahim and M\"{u}ller, Jonas and Saini, Harry and Levi, Yam and Lorenz, Dominik and Sauer, Axel and Boesel, Frederic and Podell, Dustin and Dockhorn, Tim and English, Zion and Rombach, Robin},
  booktitle = {ICML},
  year = 	 {2024}
}

@article{deepseekmath,
  title={Deepseekmath: Pushing the limits of mathematical reasoning in open language models},
  author={Shao, Zhihong and Wang, Peiyi and Zhu, Qihao and Xu, Runxin and Song, Junxiao and Bi, Xiao and Zhang, Haowei and Zhang, Mingchuan and Li, YK and Wu, Yang and others},
  journal={arXiv preprint arXiv:2402.03300},
  year={2024}
}

@article{deepseekr1,
  title={DeepSeek-R1 incentivizes reasoning in LLMs through reinforcement learning},
  author={Guo, Daya and Yang, Dejian and Zhang, Haowei and Song, Junxiao and Wang, Peiyi and Zhu, Qihao and Xu, Runxin and Zhang, Ruoyu and Ma, Shirong and Bi, Xiao and others},
  journal={Nature},
  volume={645},
  number={8081},
  pages={633--638},
  year={2025},
  publisher={Nature Publishing Group UK, London}
}

@article{rlhf,
  title={Training language models to follow instructions with human feedback},
  author={Ouyang, Long and Wu, Jeffrey and Jiang, Xu and Almeida, Diogo and Wainwright, Carroll and Mishkin, Pamela and Zhang, Chong and Agarwal, Sandhini and Slama, Katarina and Ray, Alex and others},
  journal={NeurIPS},
  year={2022}
}

@inproceedings{ddpo,
  title={Training diffusion models with reinforcement learning},
  author={Black, Kevin and Janner, Michael and Du, Yilun and Kostrikov, Ilya and Levine, Sergey},
  booktitle={ICLR},
  year={2024}
}

@article{dpok,
  title={DPOK: Reinforcement learning for fine-tuning text-to-image diffusion models},
  author={Fan, Ying and Watkins, Olivia and Du, Yuqing and Liu, Hao and Ryu, Moonkyung and Boutilier, Craig and Abbeel, Pieter and Ghavamzadeh, Mohammad and Lee, Kangwook and Lee, Kimin},
  journal={NeurIPS},
  year={2023}
}

@inproceedings{draft,
  title={Directly fine-tuning diffusion models on differentiable rewards},
  author={Clark, Kevin and Vicol, Paul and Swersky, Kevin and Fleet, David},
  booktitle={ICLR},
  year={2024}
}

@article{dancegrpo,
  title={Dancegrpo: Unleashing grpo on visual generation},
  author={Xue, Zeyue and Wu, Jie and Gao, Yu and Kong, Fangyuan and Zhu, Lingting and Chen, Mengzhao and Liu, Zhiheng and Liu, Wei and Guo, Qiushan and Huang, Weilin and others},
  journal={arXiv preprint arXiv:2505.07818},
  year={2025}
}

@inproceedings{alphagrpo,
  title={AlphaGRPO: Unlocking Self-Reflective Multimodal Generation in Unified Multimodal Models via Decompositional Verifiable Reward},
  author={Huang, Runhui and Wu, Jie and Yang, Rui and Liu, Zhe and Zhao, Hengshuang},
  booktitle={ICML},
  year={2026}
}

@article{hpsv2,
  title={Human preference score v2: A solid benchmark for evaluating human preferences of text-to-image synthesis},
  author={Wu, Xiaoshi and Hao, Yiming and Sun, Keqiang and Chen, Yixiong and Zhu, Feng and Zhao, Rui and Li, Hongsheng},
  journal={arXiv preprint arXiv:2306.09341},
  year={2023}
}

@article{imagereward,
  title={Imagereward: Learning and evaluating human preferences for text-to-image generation},
  author={Xu, Jiazheng and Liu, Xiao and Wu, Yuchen and Tong, Yuxuan and Li, Qinkai and Ding, Ming and Tang, Jie and Dong, Yuxiao},
  journal={NeurIPS},
  year={2023}
}

@InProceedings{hpsv3,
    author    = {Ma, Yuhang and Wu, Xiaoshi and Sun, Keqiang and Li, Hongsheng},
    title     = {HPSv3: Towards Wide-Spectrum Human Preference Score},
    booktitle = {ICCV},
    year      = {2025}
}

@article{spectrareward,
  title={Read It Back: Pretrained MLLMs Are Zero-Shot Reward Models for Text-to-Image Generation},
  author={Huang, Runhui and Zhang, Qihui and Liu, Zhe and Gao, Yu and Wu, Jie and Zhao, Hengshuang},
  journal={arXiv preprint arXiv:2607.11886},
  year={2026}
}

@inproceedings{ict,
  title={Enhancing reward models for high-quality image generation: Beyond text-image alignment},
  author={Ba, Ying and Zhang, Tianyu and Bai, Yalong and Mo, Wenyi and Liang, Tao and Su, Bing and Wen, Ji-Rong},
  booktitle={ICCV},
  year={2025}
}

@inproceedings{diffusiondpo,
  title={Diffusion model alignment using direct preference optimization},
  author={Wallace, Bram and Dang, Meihua and Rafailov, Rafael and Zhou, Linqi and Lou, Aaron and Purushwalkam, Senthil and Ermon, Stefano and Xiong, Caiming and Joty, Shafiq and Naik, Nikhil},
  booktitle={CVPR},
  year={2024}
}

@inproceedings{flowgrpo,
 author = {Liu, Jie and Liu, Gongye and Liang, Jiajun and Li, Yangguang and Liu, Jiaheng and Wang, Xintao and Wan, Pengfei and ZHANG, Di and Ouyang, Wanli},
 booktitle = {NeurIPS},
 title = {Flow-GRPO: Training Flow Matching Models via Online RL},
 year = {2025}
}

@inproceedings{diffusionnft,
  title={Diffusionnft: Online diffusion reinforcement with forward process},
  author={Zheng, Kaiwen and Chen, Huayu and Ye, Haotian and Wang, Haoxiang and Zhang, Qinsheng and Jiang, Kai and Su, Hang and Ermon, Stefano and Zhu, Jun and Liu, Ming-Yu},
  booktitle={ICLR},
  year={2026}
}

@inproceedings{maskgrpo,
 author = {Luo, Yifu and Hu, Xinhao and Fan, Keyu and Sun, Haoyuan and Chen, Zeyu and Xia, Bo and Zhang, Tiantian and Chang, Yongzhe and Wang, Xueqian},
 booktitle = {NeurIPS},
 title = {Reinforcement Learning Meets Masked Generative Models: Mask-GRPO for Text-to-Image Generation},
 year = {2025}
}

@article{argrpo,
  title={Ar-grpo: Training autoregressive image generation models via reinforcement learning},
  author={Yuan, Shihao and Liu, Yahui and Yue, Yang and Zhang, Jingyuan and Zuo, Wangmeng and Wang, Qi and Zhang, Fuzheng and Zhou, Guorui},
  journal={arXiv preprint arXiv:2508.06924},
  year={2025}
}

@inproceedings{t2ir1,
 author = {JIANG, Dongzhi and Guo, Ziyu and Zhang, Renrui and ZONG, ZHUOFAN and Li, Hao and Zhuo, Le and Yan, Shilin and Heng, Pheng-Ann and Li, Hongsheng},
 booktitle = {NeurIPS},
 title = {T2I-R1: Reinforcing Image Generation with Collaborative Semantic-level and Token-level CoT},
 year = {2025}
}

@article{reasongenr1,
  title={Reasongen-r1: Cot for autoregressive image generation models through sft and rl},
  author={Zhang, Yu and Li, Yunqi and Yang, Yifan and Wang, Rui and Yang, Yuqing and Qi, Dai and Bao, Jianmin and Chen, Dongdong and Luo, Chong and Qiu, Lili},
  journal={arXiv preprint arXiv:2505.24875},
  year={2025}
}

@article{eggrpo,
  title={From broad exploration to stable synthesis: Entropy-guided optimization for autoregressive image generation},
  author={Song, Han and Zhou, Yucheng and Shen, Jianbing and Cheng, Yu},
  journal={arXiv preprint arXiv:2604.02355},
  year={2026}
}

@article{shortcoti,
  title={Improving chain-of-thought efficiency for autoregressive image generation},
  author={Gu, Zeqi and Georgopoulos, Markos and Dai, Xiaoliang and Ghazvininejad, Marjan and Wang, Chu and Juefei-Xu, Felix and Li, Kunpeng and Shi, Yujun and He, Zecheng and He, Zijian and others},
  journal={arXiv preprint arXiv:2510.05593},
  year={2025}
}

@inproceedings{branchgrpo,
 author = {Li, Yuming and Wang, Yikai and zhu, Yuying and Zhao, Zhongyu and Lu, Ming and She, Qi and Zhang, Shanghang},
 booktitle = {ICLR},
 title = {BranchGRPO: Stable and Efficient GRPO with Structured Branching in Diffusion Models},
 year = {2026}
}

@inproceedings{treegrpo,
  title={Treegrpo: tree-advantage GRPO for online RL post-training of diffusion models},
  author={Ding, Zheng and Ye, Weirui},
  booktitle={ICLR},
  year={2026}
}

@article{udmgrpo,
  title={UDM-GRPO: Stable and Efficient Group Relative Policy Optimization for Uniform Discrete Diffusion Models},
  author={Wang, Jiaqi and Deng, Haoge and Pan, Ting and Liu, Yang and Wang, Chengyuan and Zhang, Fan and Qi, Yonggang and Wang, Xinlong},
  journal={arXiv preprint arXiv:2604.18518},
  year={2026}
}

@article{cogrpo,
  title={Co-grpo: Co-optimized group relative policy optimization for masked diffusion model},
  author={Zhou, Renping and Ni, Zanlin and Chen, Tianyi and Liu, Zeyu and Yue, Yang and Wang, Yulin and Wang, Yuxuan and Liu, Jingshu and Huang, Gao},
  journal={arXiv preprint arXiv:2512.22288},
  year={2025}
}

@article{gcpo,
  title={Principled RL for Flow Matching Emerges from the Chunk-level Policy Optimization},
  author={Luo, Yifu and Sun, Haoyuan and Hu, Xinhao and Du, Penghui and Fan, Keyu and Li, Bo and Du, Sinan and Wan, Xu and Chen, Zhiyu and Xia, Bo and others},
  journal={arXiv preprint arXiv:2510.21583},
  year={2025}
}

@article{unigrpo,
  title={Unigrpo: Unified policy optimization for reasoning-driven visual generation},
  author={Liu, Jie and Ye, Zilyu and Yuan, Linxiao and Zhu, Shenhan and Gao, Yu and Wu, Jie and Li, Kunchang and Wang, Xionghui and Nie, Xiaonan and Huang, Weilin and others},
  journal={arXiv preprint arXiv:2603.23500},
  year={2026}
}

@inproceedings{lasro,
  title={Reward fine-tuning two-step diffusion models via learning differentiable latent-space surrogate reward},
  author={Jia, Zhiwei and Nan, Yuesong and Zhao, Huixi and Liu, Gengdai},
  booktitle={CVPR},
  year={2025}
}

@inproceedings{dollar,
  title={Dollar: Few-step video generation via distillation and latent reward optimization},
  author={Ding, Zihan and Jin, Chi and Liu, Difan and Zheng, Haitian and Singh, Krishna Kumar and Zhang, Qiang and Kang, Yan and Lin, Zhe and Liu, Yuchen},
  booktitle={ICCV},
  year={2025}
}

@inproceedings{lpo,
 author = {Zhang, Tao and Da, Cheng and Ding, Kun and Yang, Huan and jin, kun and Li, Yan and Gao, Tingting and ZHANG, Di and XIANG, SHIMING and Pan, Chunhong},
 booktitle = {NeurIPS},
 title = {Diffusion Model as a Noise-Aware Latent Reward Model for Step-Level Preference Optimization},
 year = {2025}
}

@inproceedings{opd,
  title={On-policy distillation of language models: Learning from self-generated mistakes},
  author={Agarwal, Rishabh and Vieillard, Nino and Zhou, Yongchao and Stanczyk, Piotr and Ramos Garea, Sabela and Geist, Matthieu and Bachem, Olivier},
  booktitle={ICLR},
  year={2024}
}

@article{mopd,
  title={Mopd: Multi-teacher on-policy distillation for capability integration in llm post-training},
  author={Ma, Wenhan and Wei, Jianyu and Zhao, Liang and Zhang, Hailin and Xiao, Bangjun and Li, Lei and Yang, Qibin and Gao, Bofei and Wang, Yudong and Li, Rang and others},
  journal={arXiv preprint arXiv:2606.30406},
  year={2026}
}

@article{kd,
  title={Distilling the knowledge in a neural network},
  author={Hinton, Geoffrey and Vinyals, Oriol and Dean, Jeff},
  journal={arXiv preprint arXiv:1503.02531},
  year={2015}
}

@inproceedings{seqkd,
  title={Teaching small language models to reason},
  author={Magister, Lucie Charlotte and Mallinson, Jonathan and Adamek, Jakub and Malmi, Eric and Severyn, Aliaksei},
  booktitle={Proceedings of the 61st Annual Meeting of the Association for Computational Linguistics (Volume 2: Short Papers)},
  year={2023}
}

@inproceedings{policydistillation,
  title={Policy distillation},
  author={Rusu, Andrei A and Colmenarejo, Sergio Gomez and Gulcehre, Caglar and Desjardins, Guillaume and Kirkpatrick, James and Pascanu, Razvan and Mnih, Volodymyr and Kavukcuoglu, Koray and Hadsell, Raia},
  booktitle={ICLR},
  year={2016}
}

@inproceedings{minillm,
  title={Minillm: Knowledge distillation of large language models},
  author={Gu, Yuxian and Dong, Li and Wei, Furu and Huang, Minlie},
  booktitle={ICLR},
  year={2024}
}

@inproceedings{distillm,
  title={Distillm: Towards streamlined distillation for large language models},
  author={Ko, Jongwoo and Kim, Sungnyun and Chen, Tianyi and Yun, Se-Young},
  booktitle={ICML},
  year={2024}
}

@article{opsd,
  title={Self-distilled reasoner: On-policy self-distillation for large language models},
  author={Zhao, Siyan and Xie, Zhihui and Liu, Mengchen and Huang, Jing and Pang, Guan and Chen, Feiyu and Grover, Aditya},
  journal={arXiv preprint arXiv:2601.18734},
  year={2026}
}

@article{sdrlvr,
  title={Self-distilled rlvr},
  author={Yang, Chenxu and Qin, Chuanyu and Si, Qingyi and Chen, Minghui and Gu, Naibin and Yao, Dingyu and Lin, Zheng and Wang, Weiping and Wang, Jiaqi and Duan, Nan},
  journal={arXiv preprint arXiv:2604.03128},
  year={2026}
}

@article{rosd,
  title={Beyond Imitation: Reflective On-Policy Self-Distillation for LLM Reasoning},
  author={Zhao, Ziqi and Ma, Xinyu and Yang, Liu and Feng, Yujie and Shi, Daiting and He, Jingzhou and Xin, Xin and Ren, Zhaochun and Wu, Xiao-Ming},
  journal={arXiv preprint arXiv:2605.28014},
  year={2026}
}

@article{opdsurvey,
  title={A survey of on-policy distillation for large language models},
  author={Song, Mingyang and Zheng, Mao},
  journal={arXiv preprint arXiv:2604.00626},
  year={2026}
}

@article{camopd,
  title={Counteraction-Aware Multi-Teacher On-Policy Distillation for General Capability Recovery with Domain Preservation},
  author={Chen, Tianlei and Ou, Jiao and Liu, Ziyuan and Tang, Ruiming and Liang, Jian and Li, Han},
  journal={arXiv preprint arXiv:2605.27115},
  year={2026}
}

@inproceedings{dmd,
  title={One-step diffusion with distribution matching distillation},
  author={Yin, Tianwei and Gharbi, Micha{\"e}l and Zhang, Richard and Shechtman, Eli and Durand, Fredo and Freeman, William T and Park, Taesung},
  booktitle={CVPR},
  year={2024}
}

@article{dmd2,
  title={Improved distribution matching distillation for fast image synthesis},
  author={Yin, Tianwei and Gharbi, Micha{\"e}l and Park, Taesung and Zhang, Richard and Shechtman, Eli and Durand, Fredo and Freeman, William T},
  journal={NeurIPS},
  year={2024}
}

@inproceedings{tdm,
  title={Learning few-step diffusion models by trajectory distribution matching},
  author={Luo, Yihong and Hu, Tianyang and Sun, Jiacheng and Cai, Yujun and Tang, Jing},
  booktitle={ICCV},
  year={2025}
}

@article{flowopd,
  title={Flow-opd: On-policy distillation for flow matching models},
  author={Fang, Zhen and Huang, Wenxuan and Zeng, Yu and Zhao, Yiming and Chen, Shuang and Feng, Kaituo and Lin, Yunlong and Chen, Lin and Chen, Zehui and Cao, Shaosheng and others},
  journal={arXiv preprint arXiv:2605.08063},
  year={2026}
}

@article{selfopd,
  title={Self-OPD: On-policy distillation for flow matching models without teacher},
  author={Zhang, Shiyi and Liu, Mushui and Tong, Yunze and He, Wanggui and Zou, Siyu and Liu, Jinlong and Yu, Yunlong and Song, Jian and Jiang, Hao and Huang, Pipei and others},
  journal={arXiv preprint arXiv:2608.26872},
  year={2026}
}

@article{faopd,
  title={Adversarial Dual On-Policy Distillation from Expressive Teacher},
  author={Wan, Zhenglin and Wu, Jingxuan and Yu, Xingrui and Zhang, Chubin and Lei, Mingcong and An, Bo and Tsang, Ivor W and You, Yang},
  journal={arXiv preprint arXiv:2605.27095},
  year={2026}
}

@article{diffusionopsd,
  title={On-Policy Self-Distillation in Diffusion Models},
  author={Zhou, Wei and Zhu, Xiongwei and Kong, Lingdong and Chen, Bo and Zhang, Lei and Liang, Yongyuan and Hou, Xiaoxia and Tian, Ye and Sun, Xian and Wang, Yingshuo and others},
  journal={arXiv preprint arXiv:2608.24646},
  year={2026}
}

@article{opsdv,
  title={OPSD-V: On-Policy Self-Distillation for Post-Training Few-Step Autoregressive Video Generators},
  author={Liu, Hongyu and Wang, Chun and Gao, Feng and He, Xuanhua and Ma, Yue and Wan, Ziyu and Zhang, Yong and Wei, Xiaoming and Chen, Qifeng},
  journal={arXiv preprint arXiv:2607.08766},
  year={2026}
}

@article{varkd,
  title={Knowledge Distillation for Visual Autoregressive Models},
  author={Peruzzo, Elia and Bhowmik, Aritra and Sautiere, Guillaume and Asano, Yuki M and Habibian, Amirhossein},
  journal={arXiv preprint arXiv:2606.06078},
  year={2026}
}

@article{blip3o,
  title={Blip3-o: A family of fully open unified multimodal models-architecture, training and dataset},
  author={Chen, Jiuhai and Xu, Zhiyang and Pan, Xichen and Hu, Yushi and Qin, Can and Goldstein, Tom and Huang, Lifu and Zhou, Tianyi and Xie, Saining and Savarese, Silvio and others},
  journal={arXiv preprint arXiv:2505.09568},
  year={2025}
}

@article{sharegpt,
  title={Sharegpt-4o-image: Aligning multimodal models with gpt-4o-level image generation},
  author={Chen, Junying and Cai, Zhenyang and Chen, Pengcheng and Chen, Shunian and Ji, Ke and Wang, Xidong and Yang, Yunjin and Wang, Benyou},
  journal={arXiv preprint arXiv:2506.18095},
  year={2025}
}

@inproceedings{areal,
 author = {Fu, Wei and Gao, Jiaxuan and Shen, Xujie and Zhu, Chen and Mei, Zhiyu and He, Chuyi and Xu, Shusheng and Wei, Guo and Mei, Jun and Wang, Jiashu and Yang, Tongkai and Yuan, Binhang and WU, YI},
 booktitle = {NeurIPS},
 title = {AREAL: A Large-Scale Asynchronous Reinforcement Learning System for Language Reasoning},
 year = {2025}
}

@inproceedings{verlasync,
  title   = {HybridFlow: A Flexible and Efficient RLHF Framework},
  author  = {Guangming Sheng and Chi Zhang and Zilingfeng Ye and Xibin Wu and Wang Zhang and Ru Zhang and Yanghua Peng and Haibin Lin and Chuan Wu},
  year    = {2025},
  booktitle = {EuroSys}
}

@inproceedings{asyncrlhf,
  title={Asynchronous rlhf: Faster and more efficient off-policy rl for language models},
  author={Noukhovitch, Michael and Huang, Shengyi and Xhonneux, Sophie and Hosseini, Arian and Agarwal, Rishabh and Courville, Aaron},
  booktitle={ICLR},
  year={2025}
}

@inproceedings{ardpo,
  title = {Delving into RL for Image Generation with CoT: A Study on DPO vs. GRPO},
  author = {Tong, Chengzhuo and Guo, Ziyu and Zhang, Renrui and Shan, Wenyu and Wei, Xinyu and Xing, Zhenghao and Li, Hongsheng and Heng, Pheng-Ann},
  booktitle = {NeurIPS},
  year = {2025}
}

@article{raft,
  title={{RAFT}: Reward rAnked FineTuning for Generative Foundation Model Alignment},
  author={Hanze Dong and Wei Xiong and Deepanshu Goyal and Yihan Zhang and Winnie Chow and Rui Pan and Shizhe Diao and Jipeng Zhang and KaShun SHUM and Tong Zhang},
  journal={Transactions on Machine Learning Research},
  year={2023}
}

@inproceedings{seqkd2016,
  title={Sequence-level knowledge distillation},
  author={Kim, Yoon and Rush, Alexander M},
  booktitle={EMNLP},
  year={2016}
}

@article{longtext,
  title={X-omni: Reinforcement learning makes discrete autoregressive image generative models great again},
  author={Geng, Zigang and Wang, Yibing and Ma, Yeyao and Li, Chen and Rao, Yongming and Gu, Shuyang and Zhong, Zhao and Lu, Qinglin and Hu, Han and Zhang, Xiaosong and others},
  journal={arXiv preprint arXiv:2507.22058},
  year={2025}
}

@inproceedings{oneig,
 author = {Chang, Jingjing and Fang, Yixiao and Xing, Peng and Wu, Shuhan and Cheng, Wei and Wang, Rui and Zeng, Xianfang and Yu, Gang and Chen, Hai-Bao},
 booktitle = {NeurIPS},
 title = {OneIG-Bench: Omni-dimensional Nuanced Evaluation for Image Generation},
 year = {2025}
}
